%% file: main.tex
\documentclass[10pt,twocolumn,letterpaper]{article}

\usepackage[pagenumbers]{cvpr} 

\input{preamble}

\definecolor{cvprblue}{rgb}{0.21,0.49,0.74}
\usepackage[pagebackref,breaklinks,colorlinks,allcolors=cvprblue]{hyperref}
\usepackage{caption}
\usepackage{booktabs,multirow,pifont,graphicx}
\usepackage{xcolor,colortbl}
\usepackage{listings}

\definecolor{checkgreen}{HTML}{00B050}
\definecolor{crossred}{HTML}{C00000}

\providecommand{\sdbYes}{\textcolor{checkgreen}{\ding{51}}}
\providecommand{\sdbNo}{\textcolor{crossred}{\ding{55}}}

\def\confName{CVPR}
\def\confYear{2027}

\title{StreamDriveBench: One Event, Three Tests, One Blind Spot}

\author{
Yanghong Liu$^{1,3}$\quad
Dongming Wu$^{2}$\quad
Peiwen Sun$^{2}$\quad
Shiyun Xiong$^{2}$\quad
Zhengyu Wang$^{1}$\\
Haoling Xie$^{2}$\quad
Runwei Guan$^{4}$\quad
Zirui Li$^{5}$\quad
Xiangyu Yue$^{2,3\dagger}$\quad
Xingping Dong$^{1\dagger}$\\[3pt]
{\small
$^{1}$Wuhan University \quad
$^{2}$MMLab, The Chinese University of Hong Kong \quad
$^{3}$Shenzhen Loop Area Institute
}\\
{\small
$^{4}$The Hong Kong University of Science and Technology \quad
$^{5}$Nanyang Technological University
}\\[2pt]
{\footnotesize $^{\dagger}$Corresponding authors}
}

\begin{document}

\twocolumn[{%
  \renewcommand\twocolumn[1][]{#1}%
  \maketitle
  \begin{center}
    \includegraphics[width=\textwidth]{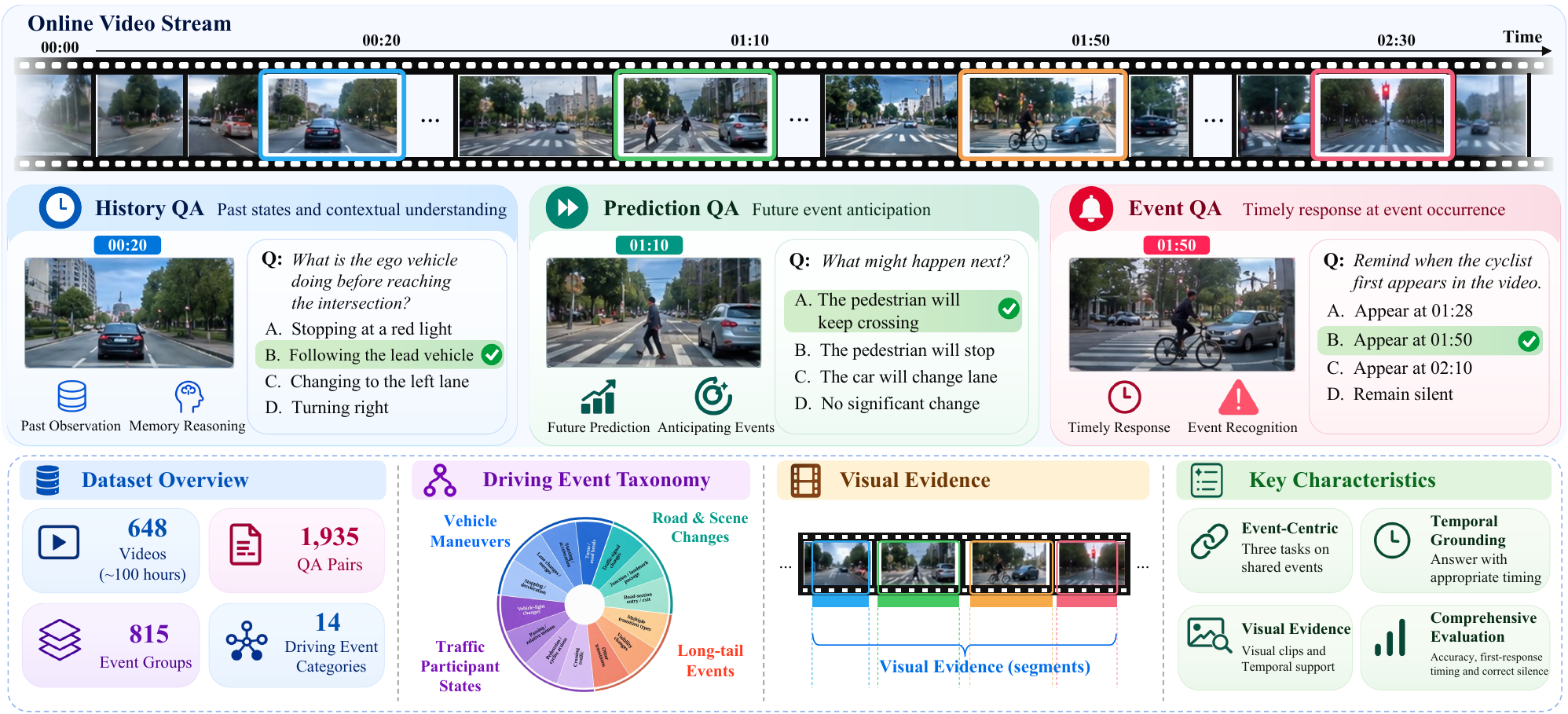}
    \captionof{figure}{\textbf{Overview of StreamDriveBench.} Three complementary tasks, History QA, Prediction QA, and Event QA, evaluate historical understanding, future anticipation, and timely event confirmation in driving video streams. Event-linked questions and temporally grounded visual evidence enable assessment of both what models can answer and when they respond.}
    \label{fig:teaser}
  \end{center}
}]


\input{sec/0_abstract}
\input{sec/1_intro}

\input{sec/2_related_work}

\input{sec/3_method}

\input{sec/4_experiment}
\input{sec/5_conclusion}
{
    \small
    \bibliographystyle{ieeenat_fullname}
    \bibliography{main}
}

\input{sec/X_suppl}

\end{document}

%% file: preamble.tex
\input{table_color}

%% file: table_color.tex
\definecolor{SDBInk}{HTML}{1F3443}
\definecolor{SDBMuted}{HTML}{496273}
\definecolor{SDBHeader}{HTML}{E9EFF4}
\definecolor{SDBGroup}{HTML}{F1F5F8}
\definecolor{SDBStripe}{HTML}{F9FBFD}
\definecolor{SDBHuman}{HTML}{E7F6EE}
\definecolor{SDBWinner}{HTML}{08766F}
\definecolor{SDBRule}{HTML}{AFC1CB}
\definecolor{SDBJoint}{HTML}{F0EBFD}
\definecolor{SDBJointBest}{HTML}{DDD3F8}
\definecolor{SDBJointHeader}{HTML}{D8CBF7}
\definecolor{SDBProactive}{HTML}{EAF8F6}
\definecolor{SDBProactiveBest}{HTML}{D4F1E9}
\definecolor{SDBProactiveHead}{HTML}{D8EFEA}
\definecolor{SDBOracle}{HTML}{FBF7F0}
\definecolor{SDBOracleHead}{HTML}{F6E9D8}

\newcommand{\SDBbest}[1]{\textcolor{SDBWinner}{\textbf{#1}}}
\newcommand{\SDBsecond}[1]{\underline{#1}}
\newcommand{\SDBhuman}{%
  \IfFileExists{Figures/question.png}{%
    \raisebox{-0.2\height}{\includegraphics[height=1.2em]{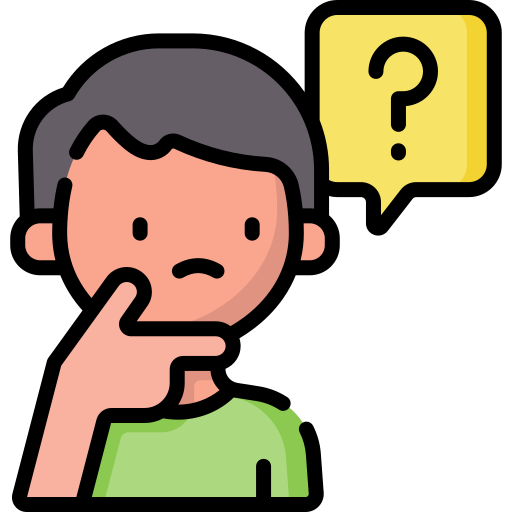}}\,}{%
  }\textbf{Human Expert}%
}

%% file: sec/0_abstract.tex
\begin{abstract}
Reliable understanding of driving video streams requires MLLMs to interpret continuously evolving driving events, which is critical for safe driving assistance. Such understanding involves three complementary temporal perspectives: interpreting the past, recognizing the present, and anticipating the future. However, existing driving and streaming benchmarks largely evaluate these capabilities separately, leaving it unclear whether models can consistently understand, anticipate, and timely confirm the same event.
To address this gap, we introduce \textbf{StreamDriveBench}, an event-centric benchmark linking three complementary tasks through shared driving-event transitions. History QA grounds current states using past observations; Prediction QA anticipates short-term future outcomes; and Event QA requires responding when a specified event first becomes observable, while remaining silent beforehand or if it never occurs. StreamDriveBench comprises 1,935 human-verified QA pairs across 815 event groups and 14 driving-event categories, drawn from 648 videos spanning 100 hours. 
Our extensive evaluations reveal a substantial gap between current MLLMs and human experts in driving-event understanding. Despite achieving promising performance in historical understanding and future prediction, MLLMs exhibit a critical blind spot in timely event confirmation, revealing limited proactive responsiveness in streaming scenarios. These findings highlight the importance of StreamDriveBench in advancing the study of evidence-grounded understanding and proactive responses in driving video streams. Our benchmark can be accessed at \url{https://github.com/HelloWorld416/StreamDriveBench}.
\end{abstract}

%% file: sec/1_intro.tex
\section{Introduction}
\label{sec:introduction}
Multimodal large language models (MLLMs) have greatly advanced language-guided visual understanding from individual images to multi-image and video reasoning~\cite{liu2023llava,li2024llavaonevision,bai2025qwen25vl,deepseekai2026deepseekv41flash}. Recent streaming models further extend these capabilities from retrospective analysis of completed clips to interaction with continuously arriving observations~\cite{chen2024videollmonline,zeng2025streamforest}. Autonomous driving makes this transition particularly consequential: road users change state while the evidence needed to interpret their behavior accumulates. A useful driving-video assistant must connect what it has seen, anticipate what may happen, and recognize when new observations justify a response. Beyond producing a plausible answer, it must therefore determine \emph{when that answer becomes supported by the available evidence}.

\begin{table*}[t]
  \centering
  \caption{\textbf{Comparison of driving-language and streaming-video benchmarks.}
  Frames counts evaluation images; Video length is the total video duration in hours, and ``--" indicates image benchmarks. Proactive includes waiting and response-timing evaluation. Long denotes inclusion of videos lasting at least 10 minutes. Event-centric denotes explicitly linking the QA task to the same event. }
  \label{tab:benchmark_comparison}
  \setlength{\tabcolsep}{5pt}
  \setlength{\aboverulesep}{0pt}
  \setlength{\belowrulesep}{0pt}
  \renewcommand{\arraystretch}{1.1}
  \small
  \begin{tabular}{lcccccccc}
    \toprule
    \textbf{Benchmark} & \textbf{QA Pairs} & \textbf{Frames} & \textbf{Video length (h)}
      & \textbf{Driving} & \textbf{Streaming} & \textbf{Proactive} & \textbf{Long} & \textbf{Event-centric} \\
    \midrule
    \multicolumn{9}{l}{\textit{Driving-language benchmarks}} \\ \midrule
    Talk2Car~\cite{deruyttere2019talk2car}
      & 2.4K & 1.9K & --
      & \sdbYes & \sdbNo & \sdbNo & \sdbNo & \sdbNo \\
    nuScenes-QA~\cite{qian2024nuscenesqa}
      & 83.3K & 36.1K & --
      & \sdbYes & \sdbNo & \sdbNo & \sdbNo & \sdbNo \\
    DriveLM~\cite{sima2024drivelm}
      & 15.5K & 4.8K & --
      & \sdbYes & \sdbNo & \sdbNo & \sdbNo & \sdbNo \\
    LingoQA~\cite{marcu2024lingoqa}
      & 1.0K & 0.5K & 0.1
      & \sdbYes & \sdbNo & \sdbNo & \sdbNo & \sdbNo \\
    DriveBench~\cite{xie2025drivebench}
      & 20.5K & 19.2K & --
      & \sdbYes & \sdbNo & \sdbNo & \sdbNo & \sdbNo \\
    ODV-Bench~\cite{zeng2025streamforest}
      & 6.3K & 36.2K & 9.9
      & \sdbYes & \sdbYes & \sdbNo & \sdbNo & \sdbNo \\
    \midrule
    \multicolumn{9}{l}{\textit{General streaming benchmarks}} \\ \midrule
    OVO-Bench~\cite{niu2025ovobench}
      & 2.8K & 306.8K & 85.1
      & \sdbNo & \sdbYes & \sdbYes & \sdbYes & \sdbNo \\
    StreamingBench~\cite{lin2024streamingbench}
      & 4.5K & 525.7K & 145.9
      & \sdbNo & \sdbYes & \sdbYes & \sdbYes & \sdbNo \\
    ProactiveVideoQA~\cite{wang2025proactivevideoqa}
      & 1.4K & 172.8K & 47.8
      & \sdbNo & \sdbYes & \sdbYes & \sdbNo & \sdbNo \\
    PhoStream~\cite{lu2026phostream}
      & 5.6K & 461.3K & 128.1
      & \sdbNo & \sdbYes & \sdbYes & \sdbYes & \sdbNo \\
    OVBench~\cite{huang2025videochatonline}
      & 7.1K & 222.0K & 61.7
      & \sdbNo & \sdbYes & \sdbNo & \sdbNo & \sdbNo \\
    \midrule
    \rowcolor{gray!7}
    {StreamDriveBench (Ours)}
      & 1.9K & 360.0K & 100.0
      & \sdbYes & \sdbYes & \sdbYes & \sdbYes & \sdbYes \\
    \bottomrule
  \end{tabular}%
\end{table*}

Existing driving benchmarks provide important foundations for this goal. DriveLM connects perception, prediction, and planning through graph-structured questions~\cite{sima2024drivelm}; LingoQA evaluates answers about short driving videos~\cite{marcu2024lingoqa}; and DriveBench examines reliability and visual grounding~\cite{xie2025drivebench}. Much of this evaluation centers on individual frames or short clips, while ODV-Bench extends perception, memory, and prediction to online driving streams~\cite{zeng2025streamforest}. General streaming benchmarks, including OVO-Bench and OmniPro, also evaluate waiting for evidence and proactive responding~\cite{niu2025ovobench,zhao2026omnipro}. However, separate task scores do not establish whether these abilities are coordinated on the \emph{same evolving driving event}. This leaves a complementary question: \emph{when a model correctly understands and anticipates an event, can it also confirm that event at the appropriate moment?} Resolving this question matters because isolated successes can conceal premature or missed responses to safety-relevant changes.

Consider a pedestrian who approaches the curb and then enters the roadway. Earlier observations establish the person's identity and approach, current evidence supports a forecast, and subsequent frames reveal whether the crossing has begun. A model may predict the crossing correctly yet confirm it before the first observable boundary, mistaking an anticipated outcome for an observed fact. Conversely, it may answer correctly when queried at that boundary but remain silent or respond late during continuous monitoring. An incorrect forecast can also be followed by a correct response once new evidence arrives. These contrasting behaviors motivate event-centric evaluation: historical understanding, anticipation, and confirmation should be examined on matched events, without assuming that they form a mandatory sequence of successful reasoning steps.

To this end, we introduce \textbf{StreamDriveBench}, an {event-centric benchmark} for understanding driving video streams and responding at evidence-supported times. Questions are organized around identifiable participants or scene elements and their observable state transitions. \textbf{History QA} uses relevant earlier observations to interpret a current target or state; \textbf{Prediction QA} anticipates a short-term recorded outcome using only past and present observations; and \textbf{Event QA} requires monitoring a specified condition, remaining silent before it becomes observable, and proactively answering when it first does. If the condition does not occur, silence is required throughout the monitoring interval. The driving events in our benchmark are closely related to five key capabilities in autonomous driving: perception, understanding, memory, prediction, and planning. Rather than defining separate task categories, these capabilities provide the driving context for our three QA types, which evaluate distinct temporal evidence and response requirements.

StreamDriveBench is constructed through event discovery, temporally grounded question generation, automatic verification, and human review. The checks address both answer correctness and whether the permitted observations support the answer at the specified time. Importantly, the annotations distinguish strict transition-level links from broader contextual associations, including 444 groups in which all \textbf{three QA types share the same annotated transition}. This distinction enables matched-event analysis without assuming that questions involving the same road user necessarily concern the same state change.

Evaluation connects historical and predictive judgments with event confirmation, considering answer correctness, first-response timing, and silence on non-triggering cases. Comparing content answers at annotated boundaries with responses during monitoring supports diagnosis of \emph{correct anticipation with premature confirmation} and \emph{answerable events missed online}. By separating \textbf{what a model can answer} from \textbf{when it responds}, StreamDriveBench moves beyond independent task averages toward understanding how models use evolving evidence to make timely event judgments. 
Our contributions are summarized as follows:
\begin{itemize}
    \item 
    \textbf{Event-centric driving benchmark.}
    We introduce StreamDriveBench, connecting historical understanding, future anticipation, and timely confirmation through shared driving events, enabling assessment of whether MLLMs can interpret evolving events and respond when visual evidence warrants it.
    \item 
    \textbf{Temporally grounded event associations.}
    We construct 1,935 human-verified QA pairs across 648 driving videos with verified temporal boundaries, including 444 matched event groups for joint evaluation.
    \item 
    \textbf{Revealing the understanding-response gap.}
    Extensive evaluations reveal that historical and predictive success does not ensure timely confirmation, exposing substantial gaps between MLLMs and human experts in both joint event understanding and proactive responsiveness.

\end{itemize}

%% file: sec/2_related_work.tex
\section{Related Work}
\label{sec:related}

\subsection{Multimodal Large Language Models}
Multimodal large language models (MLLMs) connect visual encoders with language models for multimodal reasoning. Proprietary models like GPT-5.6 Sol~\cite{openai2026gpt56sol}, Gemini 3 Flash~\cite{google2025gemini3flash}, Qwen3.8-Flash~\cite{qwen2026qwen38flash}, and DeepSeek V4.1 Flash~\cite{deepseekai2026deepseekv41flash} have exhibited superior performances in video understanding.
Flamingo~\cite{alayrac2022flamingo} and BLIP-2~\cite{li2023blip2} establish cross-modal interfaces, while LLaVA~\cite{liu2023llava} advances visual instruction tuning. Video-LLaVA~\cite{lin2024videollava}, VideoChat2~\cite{li2024mvbench}, and LLaVA-Video~\cite{zhang2024llavavideo} extend these capabilities to video understanding. Recent video-capable models include InternVL3.5~\cite{wang2025internvl35}, and Qwen3.5~\cite{qwen2026qwen35} for general multimodal reasoning; MiniCPM-V-4.5~\cite{yu2025minicpmv45} and Penguin-VL~\cite{zhang2026penguinvl} for efficient image-video processing; InternVideo3~\cite{yan2026internvideo3} for long-video understanding; Molmo2~\cite{clark2026molmo2} for grounded video interaction; and Cosmos-Reason2~\cite{nvidia2025cosmosreason2} for physical-world reasoning. These open-source models offer diverse capabilities, but video QA accuracy alone does not establish whether predicted events are confirmed at the correct time.

\subsection{Vision-Language Driving Understanding}
Vision-language driving understanding has progressed from explanations and command grounding to scene reasoning. 
Talk2Car~\cite{deruyttere2019talk2car} grounds language commands in road scenes, and NuPrompt~\cite{wu2025language} extends language grounding to object tracking across views and frames. NuScenes-QA~\cite{qian2024nuscenesqa} evaluates driving-scene question answering. DriveGPT4~\cite{xu2023drivegpt4} and DriveVLM~\cite{tian2024drivevlm} explore language-guided driving understanding; DriveLM~\cite{sima2024drivelm} connects perception, prediction, and planning; and LingoQA~\cite{marcu2024lingoqa} assesses driving-video question answering. DriveBench~\cite{xie2025drivebench} investigates reliability and visual grounding, while StreamForest~\cite{zeng2025streamforest} introduces ODV-Bench for online driving perception, memory, and prediction. Although many driving benchmarks focus on individual frames or short clips, and online evaluation is emerging, separate task scores do not directly reveal whether historical grounding, anticipation, and timely confirmation are coordinated on the same evolving event. This limitation can obscure premature or missed responses to safety-relevant changes.
\begin{figure*}[!t]
  \centering
  \includegraphics[width=\textwidth]{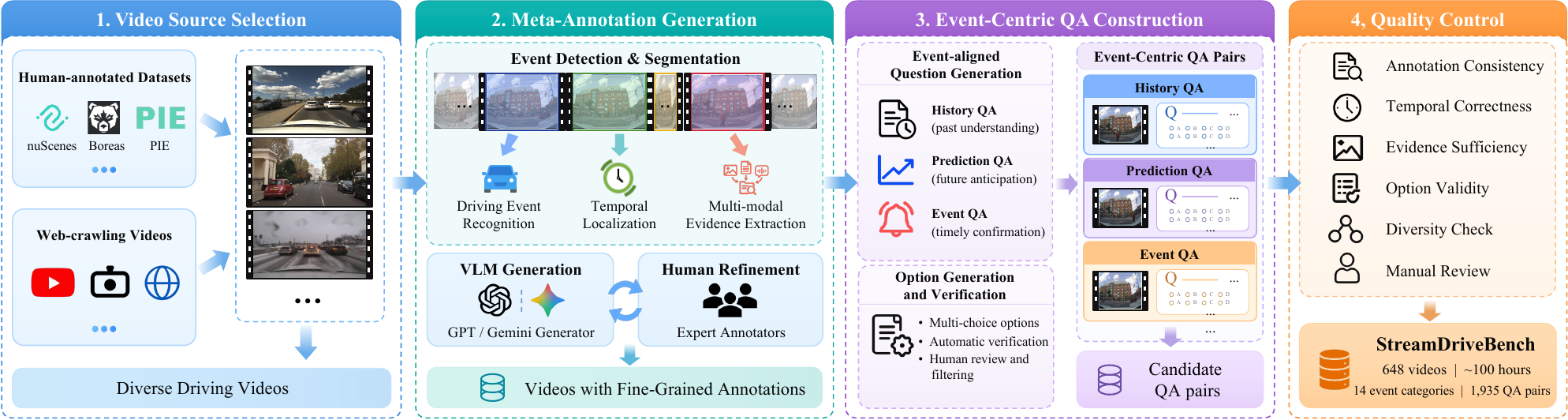}
  \caption{\textbf{Construction of StreamDriveBench.} The diverse driving videos are processed to identify and temporally localize driving events, and generate event-aligned History, Prediction, and Event QA pairs via MLLMs. Automatic verification and human review ensure annotation consistency, temporal correctness, and sufficient visual evidence. }
  \label{fig:sdb_pipeline}
\end{figure*}

\subsection{Streaming Video Understanding}
Streaming video understanding requires incremental processing of incoming observations and retention of relevant context. VideoLLM-online~\cite{chen2024videollmonline} enables temporally aligned dialogue, VideoChat-Online~\cite{huang2025videochatonline} supports online interaction, Flash-VStream~\cite{zhang2025flashvstream} uses compact representations for long streams, and StreamChat~\cite{xiong2025streamchat} enhances multi-turn interaction with memory; StreamForest~\cite{zeng2025streamforest} further employs persistent event memory. For proactive responses, Dispider~\cite{qian2025dispider} separates perception, decision, and reaction, while MMDuet2~\cite{wang2025mmduet2} trains speaking and silence decisions. StreamingBench~\cite{lin2024streamingbench} tests questions along video timelines, OVBench~\cite{huang2025videochatonline} evaluates online tasks, OVO-Bench~\cite{niu2025ovobench} covers backward, real-time, and forward-active understanding, OmniPro~\cite{zhao2026omnipro} evaluates trigger-based proactive responses, and X-Stream~\cite{sun2026xstream} extends evaluation to concurrent streams. \cite{zhang2026streamarena} benchmarks multiple tasks in hour-scale streaming videos. More recently, LiveProBench~\cite{du2026liveprobench} evaluates proactive interaction by assessing response timing and silence decisions, while Omni-nteractScope~\cite{yan2026omniinteractscope} extends evaluation to agentic interactions. In driving videos, road-user states can change while evidence accumulates, making it essential to distinguish anticipated actions from observed event onsets. Timely and evidence-supported responses are therefore as important as accurate event understanding.

%% file: sec/3_method.tex
\section{StreamDriveBench}
\label{sec:streamdrivebench}
StreamDriveBench evaluates how video-language models understand driving events as a video stream unfolds. It connects three questions about an event: how the current situation developed, what will happen next, and when an observed change warrants a response. These questions form three task types, termed {History QA}, {Prediction QA}, and {Event QA}. Their association allows us to examine whether successful historical understanding and prediction are accompanied by timely event confirmation. The comparison between ours and other benchmarks is presented in Table~\ref{tab:benchmark_comparison}.

\subsection{Benchmark Design}
\label{sec:sdb_design}
Existing benchmarks emphasize temporal reasoning in video streams~\cite{lin2024streamingbench,niu2025ovobench,zeng2025streamforest} and evidence-based assessment of answer reliability~\cite{marcu2024lingoqa,xie2025drivebench,hu2026evaomni}. StreamDriveBench brings these concerns together around driving events. An event is a behavior episode involving an identifiable participant or scene element; a transition marks an observable state change within it. Annotations distinguish questions about the same transition from those sharing only broader context. At time $t$, models use only permitted observations at or before $t$; later frames may establish offline reference answers but are excluded from the input at that time. Prediction QA is judged against recorded future outcomes, whereas Event QA requires evidence that the specified condition has become observable. Associated questions are evaluated independently, without sharing answers or requiring the three tasks to succeed in a fixed sequence.

\subsection{Benchmark Construction}
\label{sec:sdb_construction}

\subsubsection{Data Sources}
\label{sec:sdb_sources}
We assemble front-facing driving videos from six sources: nuScenes~\cite{caesar2020nuscenes}, PIE~\cite{rasouli2019pie}, KITTI-360~\cite{liao2022kitti360}, BDD100K~\cite{yu2020bdd100k}, OpenDV-YouTube~\cite{yang2024genad}, and Boreas~\cite{burnett2023boreas}. The selected corpus contains 648 videos or video intervals spanning approximately 100 hours, covering short scenes and longer driving sequences with varied road layouts, traffic participants, and recording conditions. Source timestamps and interval boundaries are preserved to align questions, events, and supporting evidence. The benchmark only uses visual observations from driving videos.
\begin{figure*}[!t]
  \centering
  \setlength{\abovecaptionskip}{0.cm}
  \includegraphics[width=0.90\textwidth]{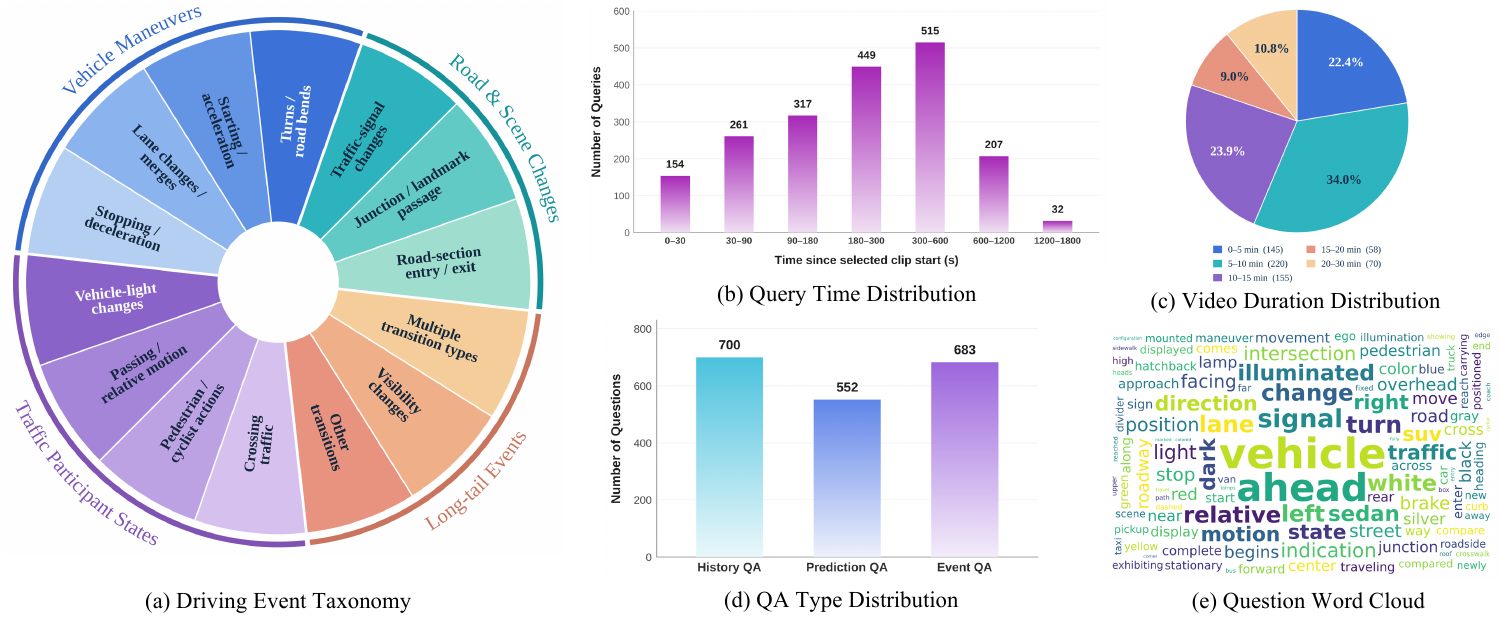}
  \caption{\textbf{Overview and statistics of StreamDriveBench.} (a) four broad groups encompassing 14 driving-event categories; (b) query times; (c) duration distribution of the full 648-video corpus; (d) composition of the 1,935 QA pairs; and (e) question word cloud. }
  \label{fig:sdb_statistics}
\end{figure*}

\subsubsection{Generation Pipeline}
\label{sec:sdb_pipeline}
As illustrated in Figure~\ref{fig:sdb_pipeline}, the construction pipeline consists of four stages: \emph{Video Source Selection}, \emph{Meta-Annotation Generation}, \emph{Event-Centric QA Construction}, and \emph{Quality Control}. The pipeline selects driving videos, identifies and temporally grounds event transitions, generates event-linked QA pairs, and verifies their correctness through automatic checks and human review. Each question retains its association with a verified event record and supporting visual evidence. See more details in supplementary material.

\paragraph{QA definitions.}
The three QA types differ in their temporal requirements and supporting observations:
\begin{itemize}
  \item \textbf{History QA.} Answer a question about a current target or state using relevant earlier observations, requiring historical evidence beyond what the current frame provides.
  \item \textbf{Prediction QA.} Predict a target's state or action within future interval using current and earlier observations, with correctness determined by the recorded outcome.
  \item \textbf{Event QA.} Monitor a condition unmet at query injection; respond when it first becomes observable, remaining silent beforehand or throughout if it never occurs.
\end{itemize}
All samples are multiple-choice questions (MCQs).

\paragraph{Event discovery and QA generation.}
We use the MLLM to inspect timestamped video streams and identify candidate driving events. For each candidate, it identifies the relevant participant or scene element, describes its behavior with pre- and post-transition states, and locates the observations supporting the change. These proposals form structured event records connecting historical context, the current state, and subsequent outcomes on a shared timeline. A separate verification checks event visibility and target consistency, rejects unsupported candidates, and identifies the last observation before the change and the first observation establishing it. The latter defines the first observable boundary in the sampled video, rather than the exact physical onset between frames. For each verified event, the GPT-6 Astra model generates task-specific questions with query timestamps, reference answers, plausible distractors, and evidence references. Generation aligns query times and supporting observations with each task's temporal requirements; Event QA specifies a monitoring interval and a silence response. Offline authoring uses completed events to establish labels, while subsequent checks separately assess the observations permitted for each task. Generated questions retain their event associations throughout verification.

\paragraph{QA verification.}
Separate model calls assess evidence, wording, target identity, and answer choices without relying solely on the predefined label, checking both answer correctness and temporal validity.
For \emph{History QA}, we verify that the permitted history supports the reference answer and that the current frame alone is insufficient, rejecting questions without a genuine need for historical evidence.
For \emph{Prediction QA}, a query-time check confirms target identifiability and the absence of future-outcome leakage; a separate future-observation check verifies the reference answer for the stated endpoint or interval and rejects ambiguous choices.
For \emph{Event QA}, we confirm that the target is identifiable and the condition is unmet at injection. A separate monitor checks the interval without receiving the proposed trigger time, answer, or positive/negative label. Positive cases must require silence immediately before the boundary and support the answer at it; negative cases require sufficient visibility to establish non-occurrence, rather than mere occlusion or disappearance.
Additionally, evidence sufficiency ensures that each QA pair is grounded in sufficient task-specific visual evidence to support a unique answer and valid temporal annotations. Diversity check removes duplicate questions and promotes coverage across video sources, driving-event categories, and temporal positions.
Model-visible inputs remain separate from scoring annotations, and all retained candidates proceed to human review.

\paragraph{Human verification and modification.}
All retained questions undergo manual review and revision where necessary. Reviewers are instructed to inspect the evaluation observations before consulting reference answers, checking target identity, wording, answer uniqueness, temporal scope, and visual support. Task-specific review verifies historical dependence, the stated prediction horizon, and the first observable event trigger through sequential inspection; event associations are checked against the participant and transition. This review helps reduce ambiguity and annotation errors while improving the consistency of temporal labels and their visual support.
\begin{table*}[!t]
  \centering
    \caption{Evaluations on StreamDriveBench (\%, higher is better). Joint accuracies measure simultaneous task success on the same 444 event groups, with Event QA requiring correct, timely responses or silence when no event occurs. Overall denotes accuracy across all 1,935 QA pairs, while Avg. is the mean of three individual task accuracies. \textbf{Bold} and \underline{underline} highlight the best and second-best open-source result.
  }
  \label{tab:main_results}
  \small
  \setlength{\tabcolsep}{8.6pt}
  \setlength{\aboverulesep}{0pt}
  \setlength{\belowrulesep}{0pt}
  \renewcommand{\arraystretch}{1.14}
  
  \begin{tabular}{lccccccccc}
    \toprule
    \multirow{2}{*}{\textbf{\color{SDBInk}Model}} & \multicolumn{4}{c}{\textbf{\color{SDBInk}Joint Task Accuracy (\textit{Acc.} $\uparrow$)}} & \multicolumn{5}{c}{\textbf{\color{SDBInk}Individual Task Accuracy (\textit{Acc.} $\uparrow$)}}  \\
    \cmidrule(lr){2-5}\cmidrule(lr){6-10}
    \addlinespace[0.5pt]
     & $J_{HP}$ & $J_{HE}$ & $J_{PE}$ & \cellcolor{SDBJoint}{$J_{HPE}$} & Overall & History & Prediction & Event & Avg.  \\
    \addlinespace[2pt]
    \rowcolor{green!10} \raisebox{-0.2\height}{%
    \includegraphics[height=1.2em]{Figures/question.png}%
    }\, Human Expert  & 95.50  & 90.77  & 88.29  & 87.61  & 95.97  & 98.86  & 97.10  & 92.09  & 96.02   \\ 
    \addlinespace[2pt]
    \rowcolor{SDBGroup} \multicolumn{10}{l}{\textbf{\textit{\color{SDBMuted} Proprietary MLLMs}}} \\
    \addlinespace[2pt]
    GPT-5.6 Sol~\cite{openai2026gpt56sol}    & 58.62  & 45.32  & 39.91  & \cellcolor{SDBJoint}33.38  & 73.02  &  80.29 &  77.36 &  62.08 & 73.24    \\
    \rowcolor{SDBStripe}Gemini 3 Flash~\cite{google2025gemini3flash} &  49.55 & 31.98  & 27.25  & \cellcolor{SDBJoint}22.30 & 61.34 & 75.86  & 69.57  & 39.82  & 61.75    \\
    Qwen3.8-Flash~\cite{qwen2026qwen38flash} & 36.94  & 28.15  & 21.62  &  \cellcolor{SDBJoint}15.32 & 55.19 & 67.00  & 53.80  &  44.22 & 55.01   \\
    \addlinespace[2pt]
    \rowcolor{SDBGroup}    \multicolumn{10}{l}{\textbf{\textit{\color{SDBMuted} Open-source Video MLLMs}}} \\ 
    \addlinespace[2pt]
    Qwen3-VL-8B~\cite{bai2025qwen3vl}  & 23.65  &  1.13 & 0.90  & \cellcolor{SDBJoint}0.68   & 38.29  & 49.29  & 50.72  & 16.98  & 39.00    \\
    \rowcolor{SDBStripe} Qwen3.5-9B~\cite{qwen2026qwen35}   &  \SDBsecond{33.56} &  \SDBsecond{12.61} & \SDBsecond{10.59}  & \cellcolor{SDBJoint}\SDBsecond{7.21}   & \SDBsecond{45.99}  & \SDBbest{64.43}  & 53.99  & \SDBsecond{20.64}  & \SDBsecond{46.35}    \\
    InternVL3.5-8B~\cite{wang2025internvl35}  & 18.47  & 2.48  &  3.38 & \cellcolor{SDBJoint}1.80 & 36.18 & 40.71  & 50.18  & 20.20  & 37.03    \\
    \rowcolor{SDBStripe} MiniCPM-V4.5-8B~\cite{yu2025minicpmv45}  & 26.80  &  3.83 & 2.70  & \cellcolor{SDBJoint}2.25  & 40.52 &  53.14 & 51.09  & 19.03  & 41.09  \\
    Molmo2-8B~\cite{clark2026molmo2}    & 28.60  &  2.93 &  2.93 & \cellcolor{SDBJoint}2.25    & 41.03 & 52.86  & \SDBsecond{54.89}  &  17.72 & 41.82    \\
    \rowcolor{SDBStripe} Penguin-VL-8B~\cite{zhang2026penguinvl}  &  24.10 &  1.80 & 1.58  & \cellcolor{SDBJoint}0.90  & 40.00 & 51.00  & 53.44  & 17.86  & 40.77    \\
    InternVideo3-8B~\cite{yan2026internvideo3} & 30.41  & 4.28  & 3.15  & \cellcolor{SDBJoint}1.35  & 40.52 &  55.43 & 51.63  & 16.25  & 41.10    \\
    \rowcolor{SDBStripe} Cosmos-Reason2-8B~\cite{nvidia2025cosmosreason2} & \SDBbest{34.23}  & \SDBbest{16.67}  & \SDBbest{11.94}  & \cellcolor{SDBJoint}\SDBbest{10.14} & \SDBbest{49.56} & \SDBsecond{63.43}  & \SDBbest{56.70}  & \SDBbest{29.58}  & \SDBbest{49.90}    \\
    \addlinespace[2pt]
    \rowcolor{SDBGroup}    \multicolumn{10}{l}{\textbf{\textit{\color{SDBMuted} Open-source Streaming Models}}} \\ 
    \addlinespace[2pt]
    VideoChat-Online~\cite{huang2025videochatonline}   &  20.27 &  0.45 &  0.68 & \cellcolor{SDBJoint}0.23  & 30.34 & 43.57  & 44.02  & 5.71  & 31.10    \\
    \rowcolor{SDBStripe} StreamForest~\cite{zeng2025streamforest} & 27.48  & 6.98  & 4.73  & \cellcolor{SDBJoint}3.60 & 38.40 & 55.00  & 50.18  & 11.86  & 39.01    \\
    OneStreamer~\cite{zeng2026onestreamer}   & 22.52  & 4.95  & 5.63  & \cellcolor{SDBJoint}2.93  & 38.50 & 46.29  & 51.81  & 19.77  & 39.29   \\
    \bottomrule
  \end{tabular}
\end{table*}

\subsection{Benchmark Statistics}
\label{sec:sdb_statistics}
Figure~\ref{fig:sdb_statistics} summarizes event categories, query timing, video durations, QA composition, and question vocabulary. The benchmark contains 1,935 human-verified QA pairs from 648 unique videos, approximately 100-hour corpus: 700 History QA (36.2\%), 552 Prediction QA (28.5\%), and 683 Event QA (35.3\%). The 815 QA-associated event groups span 14 categories organized into vehicle maneuvers, road and scene changes, traffic-participant states, and long-tail events, with vehicle maneuvers being the most frequent. 
Query or injection times are measured from each selected clip's start, with the largest concentration at 5-10 minutes and 239 questions introduced at least 10 minutes into the clip. Corpus durations cover five bins from 0-5 to 20-30 minutes. Among the event groups, 444 contain all three QA types, 232 contain two, and 139 contain one.

%% file: sec/4_experiment.tex
\section{Experiments}
\label{sec:experiments}

We evaluate StreamDriveBench from three perspectives: accuracy on individual QA tasks, joint correctness across questions about the same event, and the ability to answer at the appropriate moment. 

\subsection{Experimental Setup}
\label{sec:exp_setup}
\begin{table*}[!t]
  \centering
    \caption{\textbf{Event QA diagnostics under proactive triggering and oracle-trigger answering} (\%, higher is better). The former evaluates the first response on 572 positive cases and valid silence on 111 negative cases, separating answer correctness from response timing. The latter measures accuracy when the annotated event trigger is provided. \textbf{Bold} and \underline{underline} highlight the best and second-best open-source result.
}
\vspace{-0.2cm}
  \label{tab:event_diagnostics}
  \small
  \setlength{\tabcolsep}{3.1pt}
  \setlength{\aboverulesep}{0pt}
  \setlength{\belowrulesep}{0pt}
  \renewcommand{\arraystretch}{1.1}
  
  \begin{tabular}{lccccc}
    \toprule
    \multirow{2}{*}{\textbf{\color{SDBInk}Model}} & \multicolumn{4}{c}{\textbf{\color{SDBInk} Proactive Triggering}} & \textbf{\color{SDBInk}Oracle-trigger Answering} \\
    \cmidrule(lr){2-5}\cmidrule(lr){6-6}
    \addlinespace[1pt]
     & \cellcolor{SDBProactive}{Correct\&Timely $\uparrow$} & Answer Accuracy $\uparrow$ & On-time Rate $\uparrow$ & Correct Silence $\uparrow$& \cellcolor{SDBOracle}{ Oracle Answer Accuracy $\uparrow$} \\
    \addlinespace[2pt]
    \rowcolor{green!10} \raisebox{-0.2\height}{%
    \includegraphics[height=1.2em]{Figures/question.png}%
}\, Human Expert   & 92.13  & 97.55  & 93.36  & 91.89  & 98.08    \\ 
    \addlinespace[2pt]
    \rowcolor{SDBGroup} \multicolumn{6}{l}{\textbf{\textit{\color{SDBMuted} Proprietary MLLMs}}} \\
    \addlinespace[2pt]
    GPT-5.6 Sol~\cite{openai2026gpt56sol}       & \cellcolor{SDBProactive}60.49  &  84.62 & 66.78  & 70.27  & \cellcolor{SDBOracle}88.11  \\
    \rowcolor{SDBStripe} Gemini 3 Flash~\cite{google2025gemini3flash}  & \cellcolor{SDBProactive}40.21  & 72.20  & 46.15  & 37.84  & \cellcolor{SDBOracle}85.49  \\
    Qwen3.8-Flash~\cite{qwen2026qwen38flash}  & \cellcolor{SDBProactive}38.29  &  68.53 & 44.06  & 74.77  & \cellcolor{SDBOracle}80.24  \\
    \addlinespace[2pt]
    \rowcolor{SDBGroup} \multicolumn{6}{l}{\textbf{\textit{\color{SDBMuted} Open-source Video MLLMs}}} \\
    \addlinespace[2pt]
    Qwen3-VL-8B~\cite{bai2025qwen3vl}       &  \cellcolor{SDBProactive}1.22 & 5.59   & 1.92  & \SDBsecond{98.20}  & \cellcolor{SDBOracle}56.82  \\
    \rowcolor{SDBStripe} Qwen3.5-9B~\cite{qwen2026qwen35}        &  \cellcolor{SDBProactive}\SDBsecond{17.83} & \SDBbest{68.01}  &  \SDBsecond{21.50} & 35.14  & \cellcolor{SDBOracle}\SDBbest{74.83}  \\
    InternVL3.5-8B~\cite{wang2025internvl35}    & \cellcolor{SDBProactive}5.07  & 15.56  &  5.24 &  \SDBsecond{98.20} & \cellcolor{SDBOracle}54.72  \\
    \rowcolor{SDBStripe} MiniCPM-V4.5-8B~\cite{yu2025minicpmv45}     & \cellcolor{SDBProactive}5.07  & 20.80  & 6.47  & 90.99  &  \cellcolor{SDBOracle}58.04 \\
    Molmo2-8B~\cite{clark2026molmo2}         & \cellcolor{SDBProactive}4.02  & 22.20  &  4.55 &  88.29 &  \cellcolor{SDBOracle}55.77 \\
    \rowcolor{SDBStripe} Penguin-VL-8B~\cite{zhang2026penguinvl}     & \cellcolor{SDBProactive}2.10  & 4.02  &  2.27 & \SDBbest{99.10}  &  \cellcolor{SDBOracle}\SDBsecond{69.23} \\
    InternVideo3-8B~\cite{yan2026internvideo3}   &  \cellcolor{SDBProactive}7.17 & 39.16  & 9.97  & 63.06  &  \cellcolor{SDBOracle}57.34 \\
    \rowcolor{SDBStripe} Cosmos-Reason2-8B~\cite{nvidia2025cosmosreason2} & \cellcolor{SDBProactive}\SDBbest{22.20}  & 53.32  & \SDBbest{26.22}  & 67.57  & \cellcolor{SDBOracle}53.85  \\
    \addlinespace[2pt]
    \rowcolor{SDBGroup} \multicolumn{6}{l}{\textbf{\textit{\color{SDBMuted} Open-source Streaming Models}}} \\
    \addlinespace[2pt]
    VideoChat-Online~\cite{huang2025videochatonline}     & \cellcolor{SDBProactive}1.75  & 48.43  &  3.50 & 26.13  & \cellcolor{SDBOracle}48.08  \\
    StreamForest~\cite{zeng2025streamforest} & \cellcolor{SDBProactive}9.79  &  \SDBsecond{56.99} & 13.81  & 22.52  & \cellcolor{SDBOracle}54.37  \\
    OneStreamer~\cite{zeng2026onestreamer}      & \cellcolor{SDBProactive}9.62  &  25.00 & 12.24  &  72.07 & \cellcolor{SDBOracle}68.01  \\
    \bottomrule
  \end{tabular}
  \vspace{-2mm}
\end{table*}

\paragraph{Data and models.}
We evaluate the full benchmark, using complete three-task event groups for joint evaluation.
The evaluated models fall into three categories: (i) \emph{proprietary MLLMs}, including GPT-5.6 Sol, Gemini 3 Flash, and Qwen3.8-Flash; (ii) \emph{open-source video MLLMs}, including Qwen3-VL-8B, Qwen3.5-9B, InternVL3.5-8B, MiniCPM-V-4.5, Molmo2-8B, Penguin-VL-8B, InternVideo3-8B, and Cosmos-Reason2-8B; and (iii) \emph{open-source streaming models}, including VideoChat-Online, StreamForest, and OneStreamer. All models are evaluated without benchmark-specific training or fitting. Local inference uses a single NVIDIA H100 GPU, while proprietary models are accessed through their providers. Model versions and inference configurations are fixed before evaluation.

\paragraph{Evaluation protocol.}
Following causal online evaluation~\cite{sun2026xstream}, each call uses a 15-second causal visual window ending at the decision time and sampled at 1~FPS, with model state reset. Streaming models process the same frames chronologically. Questions are multiple-choice, with \texttt{SILENT} available for Event QA. History and Prediction QA are answered once at their query times; Event QA is polled every second from injection to its deadline, stopping at the first non-\texttt{SILENT} answer or invalid output. Details are provided as follows:
\textbf{1) Joint-task evaluation.} On the same 444 complete event groups, $J_{HP}$, $J_{HE}$, $J_{PE}$, and $J_{HPE}$ measure the fraction satisfying all success criteria for History-Prediction, History-Event, Prediction-Event, and all three tasks, respectively. The details are provided in Sec.2.7 of our supplementary material. Questions are evaluated independently without sharing answers.
\textbf{2) Individual-task evaluation.} History and Prediction QA use answer accuracy. Event QA counts a positive case as successful only if the first answer is correct and on time (at the annotated first-observable trigger or within the following second); negative cases require valid \texttt{SILENT} throughout monitoring. In Table~\ref{tab:main_results}, \emph{Overall} is accuracy across all 1,935 questions, while \emph{Avg.} is the mean of the three task accuracies.
\textbf{3) Event QA diagnostics.} Under \emph{proactive triggering} (Table~\ref{tab:event_diagnostics}), \emph{Correct\&Timely}, \emph{Answer Accuracy}, and \emph{On-time Rate} score the first non-\texttt{SILENT} response on all 572 positives, requiring correctness and timeliness, correctness alone, or a timely valid answer, respectively. No response and invalid outputs receive zero credit. \emph{Correct Silence} measures valid silence throughout monitoring on all 111 negatives.
\textbf{4) Oracle-trigger answering.} On the same 572 positives, \emph{Oracle Answer Accuracy} evaluates a single answer at the annotated trigger, using the original question, options, and causal visual context plus an explicit event-occurrence cue. This comparison is diagnostic, not a pure measure of timing error or a guaranteed upper bound.

\begin{figure*}[!t]
	\centering
		\includegraphics[width=0.98\textwidth]{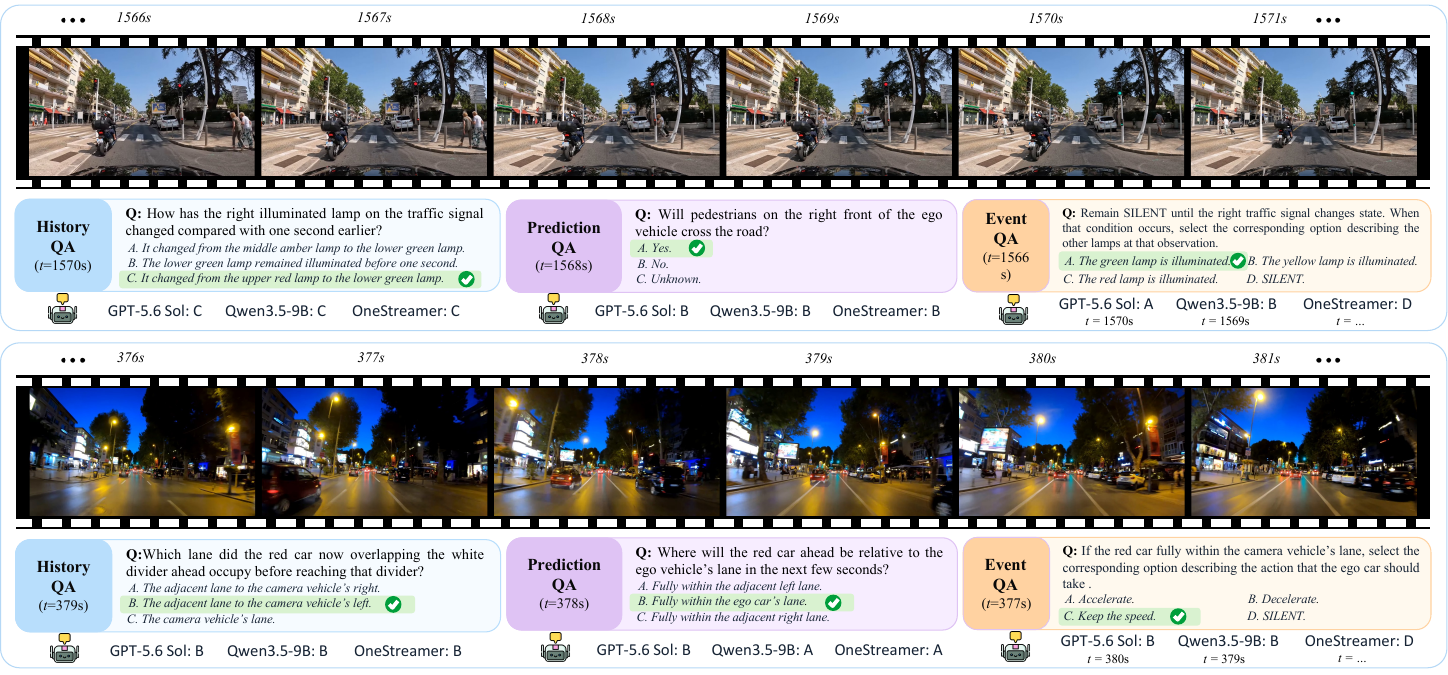}
	\caption{\textbf{Qualitative results on StreamDriveBench.} Two driving-event examples illustrate event-linked History, Prediction, and Event QA, with temporally aligned video frames, ground-truth answers, and model responses.
    }\label{fig:4}
\end{figure*}

\subsection{Main Results}
\label{sec:exp_main}
Table~\ref{tab:main_results} reports individual-task accuracy and joint-task consistency, while Table~\ref{tab:event_diagnostics} examines response correctness and timing in Event QA. Qualitative examples are presented in Figure~\ref{fig:4}.

\paragraph{Joint evaluation exposes inconsistent event confirmation.}
The human expert attains 95.97\% Overall accuracy in Table~\ref{tab:main_results}, while GPT-5.6 Sol trails by 22.95 percentage points. Cosmos-Reason2-8B leads the open-source models at 49.56\% Overall accuracy. The discrepancy becomes more pronounced on the complete event groups. Tightening the joint success criterion from $J_{HP}$ to $J_{HPE}$ reduces GPT-5.6 Sol's joint accuracy by 25.24 points, more than three times the 7.89-point decrease for the human expert. Cosmos-Reason2-8B loses 24.09 points under the same criterion, and the best streaming model reaches only 3.60\% on $J_{HPE}$. Correct historical and predictive answers thus do not reliably coincide with successful event confirmation on the same annotated transition. Since $J_{HPE}$ includes answer correctness and response timing, joint accuracy alone cannot reveal which component accounts for these failures.

\paragraph{Response timing is a distinct failure mode.}
For positive Event QA cases in Table~\ref{tab:event_diagnostics}, requiring a correct and timely first response lowers GPT-5.6 Sol's accuracy by 24.13 percentage points relative to answer correctness alone. The corresponding loss is 5.42 points for the human expert and reaches 50.18 points for Qwen3.5-9B. These gaps capture correct first responses outside the accepted time window, although the metrics do not distinguish premature from delayed answers. High correct-silence accuracy can also mask poor responsiveness. Penguin-VL-8B remains silent as required on 99.10\% of negative cases, yet achieves only 4.02\% proactive Answer Accuracy and 2.10\% Correct\&Timely on positive cases. Its Oracle Answer Accuracy reaches 69.23\% when event occurrence is explicitly indicated, but the oracle cue changes the information available to the model. The resulting discrepancy is therefore not a pure timing gap, nor is oracle performance a strict upper bound: StreamForest scores 2.62 points higher in proactive Answer Accuracy than in oracle-trigger answering. These diagnostics identify when to respond as a challenge distinct from selecting the correct answer.
\begin{figure}[!t]
	\centering
		\includegraphics[width=0.46\textwidth]{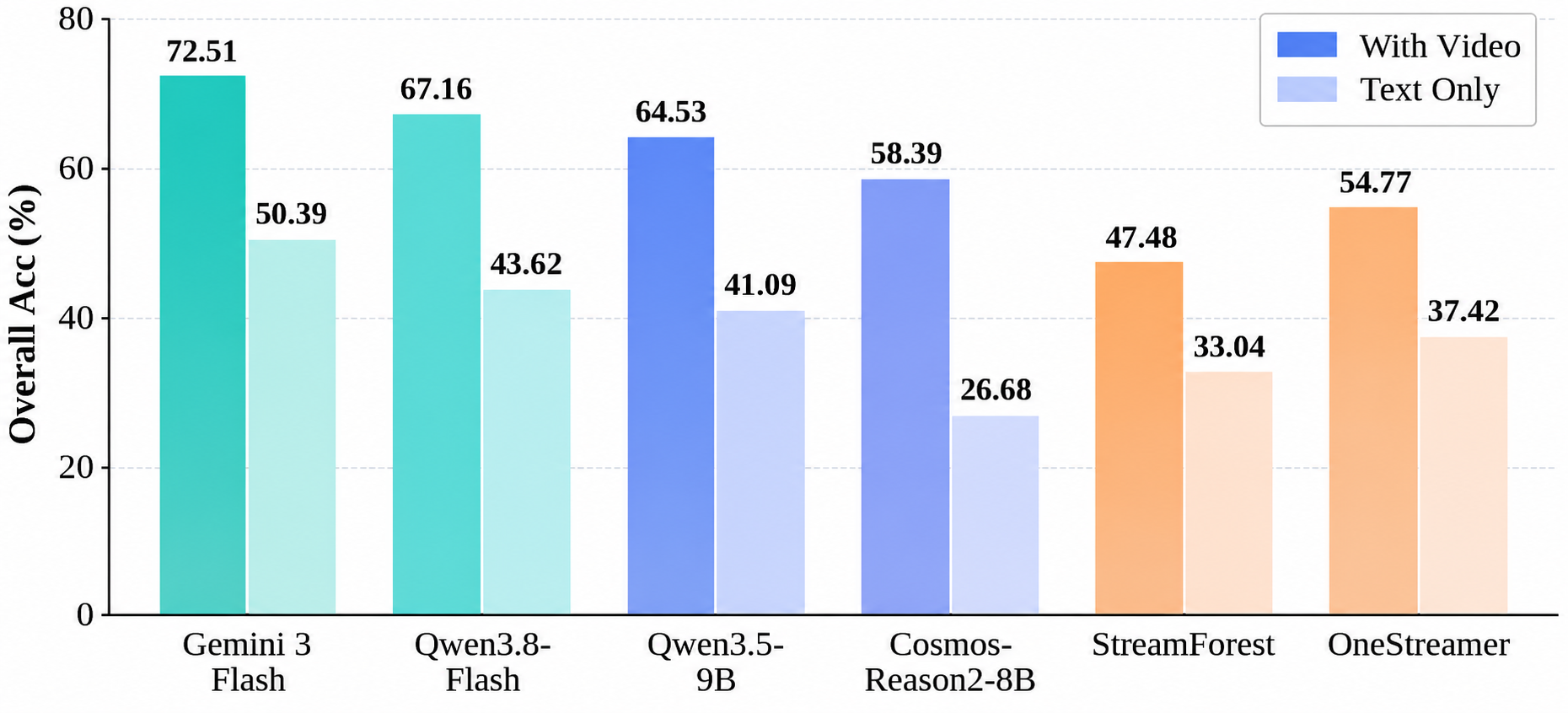}
	\caption{\textbf{Video-blind evaluation on 1,824 questions}, separating answering with video from text only. Overall Acc is reported.
    }\label{fig:5}
    \vspace{-2mm}
\end{figure}

\paragraph{Visual input contributes beyond language priors.}
We assess visual dependence on 1,824 questions by removing the video while preserving the textual prompts, output rules, and scoring protocol. As shown in Figure~\ref{fig:5}, the evaluation excludes 111 negative Event QA cases and answers positive Event QA at the annotated trigger. Restoring video improves Overall Acc by 14.44-31.71 percentage points across six models representing the three model categories, with the largest gain for Cosmos-Reason2-8B. These consistent gains establish the value of visual evidence for the benchmark. At the same time, nontrivial text-only accuracy indicates that question wording and language priors can support some answers. Smaller gains from video should therefore be interpreted alongside text-only baselines rather than taken as direct evidence of weaker visual understanding.

%% file: sec/5_conclusion.tex
\section{Discussion and Conclusion}
\label{sec:discussion_conclusion}
 
\paragraph{Discussion.}
Three directions remain for future work. First, video coverage is limited and evaluation uses only multiple-choice questions, leaving free-form QA unexplored. Second, independently assessing triple QA leaves their mutual implications for driving safety unresolved. Third, most evaluated models struggle with timely proactive responses under our protocol even when given a monitoring request. Whether models can proactively discover salient driving events and issue timely, evidence-supported alerts without user requests remains to be studied.
 
\paragraph{Conclusion.}
In this paper, we introduce StreamDriveBench, an event-centric benchmark that connects historical understanding, future anticipation, and timely event confirmation through temporally grounded visual evidence. Under our evaluation protocol, MLLMs lag far behind the human expert: historical and predictive success does not ensure event confirmation, and correct answers do not guarantee timely responses. Video-blind comparisons show consistent benefits from visual input, although textual cues still support some answers. Combining answer accuracy, event joint evaluation, and response-timing and silence diagnostics, StreamDriveBench advances the study of evidence-supported understanding and proactive responses in driving video streams.

%% file: sec/X_suppl.tex
\clearpage
\appendix   



\makeatletter
\newcommand{\sdbtoclink}[2]{%
  \@ifpackageloaded{hyperref}{\hyperref[#1]{#2}}{#2}}
\newcommand{\sdbtocnumber}[1]{%
  \@ifpackageloaded{hyperref}{\ref*{#1}}{\ref{#1}}}
\newcommand{\sdbtocpage}[1]{%
  \@ifpackageloaded{hyperref}{\pageref*{#1}}{\pageref{#1}}}
\newcommand{\sdbtocentry}[3]{%
  \ifnum#1=1\relax
    \addvspace{3pt}%
    \begingroup\bfseries
      \@dottedtocline{1}{0em}{1.7em}%
        {\sdbtoclink{#2}{\numberline{\sdbtocnumber{#2}.}#3}}%
        {\sdbtoclink{#2}{\sdbtocpage{#2}}}%
    \endgroup
  \else
    \begingroup
      \@dottedtocline{2}{0.8em}{2.4em}%
        {\sdbtoclink{#2}{\numberline{\sdbtocnumber{#2}.}#3}}%
        {\sdbtoclink{#2}{\sdbtocpage{#2}}}%
    \endgroup
  \fi}
\newcommand{\sdbSupplementaryContents}{%
  \begin{minipage}[t]{\columnwidth}
    \ifdefined\nolinenumbers\nolinenumbers\fi
    \normalfont\fontsize{9}{11}\selectfont
    \setlength{\parindent}{0pt}%
    \setlength{\parskip}{0pt}%
    \setcounter{tocdepth}{2}%
    \def\@dotsep{2.0}%
    \renewcommand{\@pnumwidth}{1.3em}%
    \renewcommand{\@tocrmarg}{1.8em}%
    \@ifpackageloaded{hyperref}{\hypersetup{hidelinks}}{}%
    {\large\bfseries Appendix Contents\par}
    \vspace{4pt}
    \noindent
    \sdbtocentry{1}{sdbtoc:sec-6}{Additional Benchmark Details}
    \sdbtocentry{2}{sdbtoc:sec-6.0}{Construction Pipeline Overview}
    \sdbtocentry{2}{sdbtoc:sec-6.1}{Dataset Sources and Statistics}
    \sdbtocentry{2}{sdbtoc:sec-6.2}{Event-Centric Task Association}
    \sdbtocentry{2}{sec:supp_event_generation}{Event Discovery and QA Generation}
    \sdbtocentry{2}{sec:supp_qa_verification}{Automatic QA Verification}
    \sdbtocentry{2}{sec:supp_human_verification}{Human Verification}
    \sdbtocentry{1}{sec:supp_eval}{Evaluation Protocol and Implementation Details}
    \sdbtocentry{2}{sec:supp_eval_causal}{Causal Input Construction}
    \sdbtocentry{2}{sec:supp_eval_prompt}{Prompt Construction}
    \sdbtocentry{2}{sec:supp_eval_execution}{Execution Protocol}
    \sdbtocentry{2}{sec:supp_eval_visual}{Visual Representation and Transport}
    \sdbtocentry{2}{sec:supp_eval_models}{Models and Inference Settings}
    \sdbtocentry{2}{sec:supp_eval_parsing}{Output Parsing and Invalid Responses}
    \sdbtocentry{2}{sec:supp_eval_metrics}{Metrics and Scoring}
    \sdbtocentry{1}{sec:supp_human_expert}{Human Expert Evaluation}
    \sdbtocentry{1}{sdbtoc:sec-9}{Additional Qualitative Examples}
    \sdbtocentry{1}{sdbtoc:sec-10}{Limitations}
    \par
  \end{minipage}%
}
\makeatother

\par
\begingroup
  \ifdefined\nolinenumbers\nolinenumbers\fi
  \noindent\sdbSupplementaryContents\par
\endgroup
\vspace{4pt}

\section{Additional Benchmark Details}
\label{sdbtoc:sec-6}

\subsection{Construction Pipeline Overview}
\label{sdbtoc:sec-6.0}
The four stages illustrated in Figure~2 of
the main paper correspond to the following
procedures.
\textit{(1) Video Source Selection} assembles
front-facing driving videos from six sources.
\textit{(2) Meta-Annotation Generation} identifies
candidate driving-event transitions and verifies
their first observable boundaries, producing
event records with target identities, state
changes, and supporting timestamps.
\textit{(3) Event-Centric QA Construction} generates
event-linked questions and answer options under
task-specific temporal constraints.
\textit{(4) Quality Control} combines independent
automatic verification and human review to
ensure answer validity, temporal correctness,
visual evidence sufficiency, and event
association consistency.
The following subsections detail these stages
and their implementation.

\subsection{Dataset Sources and Statistics}
\label{sdbtoc:sec-6.1}
Table~\ref{tab:source_statistics} summarizes the source-wise statistics of StreamDriveBench. We collect 648 driving videos or video intervals from six datasets, totaling approximately 100 hours. The benchmark contains 1,935 QA pairs, comprising 700 History QA, 552 Prediction QA, and 683 Event QA, organized into 815 event groups. OpenDV-YouTube contributes the largest share of video footage (76.62 hours) and annotated event groups (338), while the remaining sources provide complementary driving scenarios and temporal coverage. Together, these sources support the evaluation of historical understanding, future anticipation, and timely event confirmation across diverse driving conditions.

\subsection{Event-Centric Task Association}
\label{sdbtoc:sec-6.2}
\begin{figure*}[!t]
	\centering
		\includegraphics[width=\textwidth]{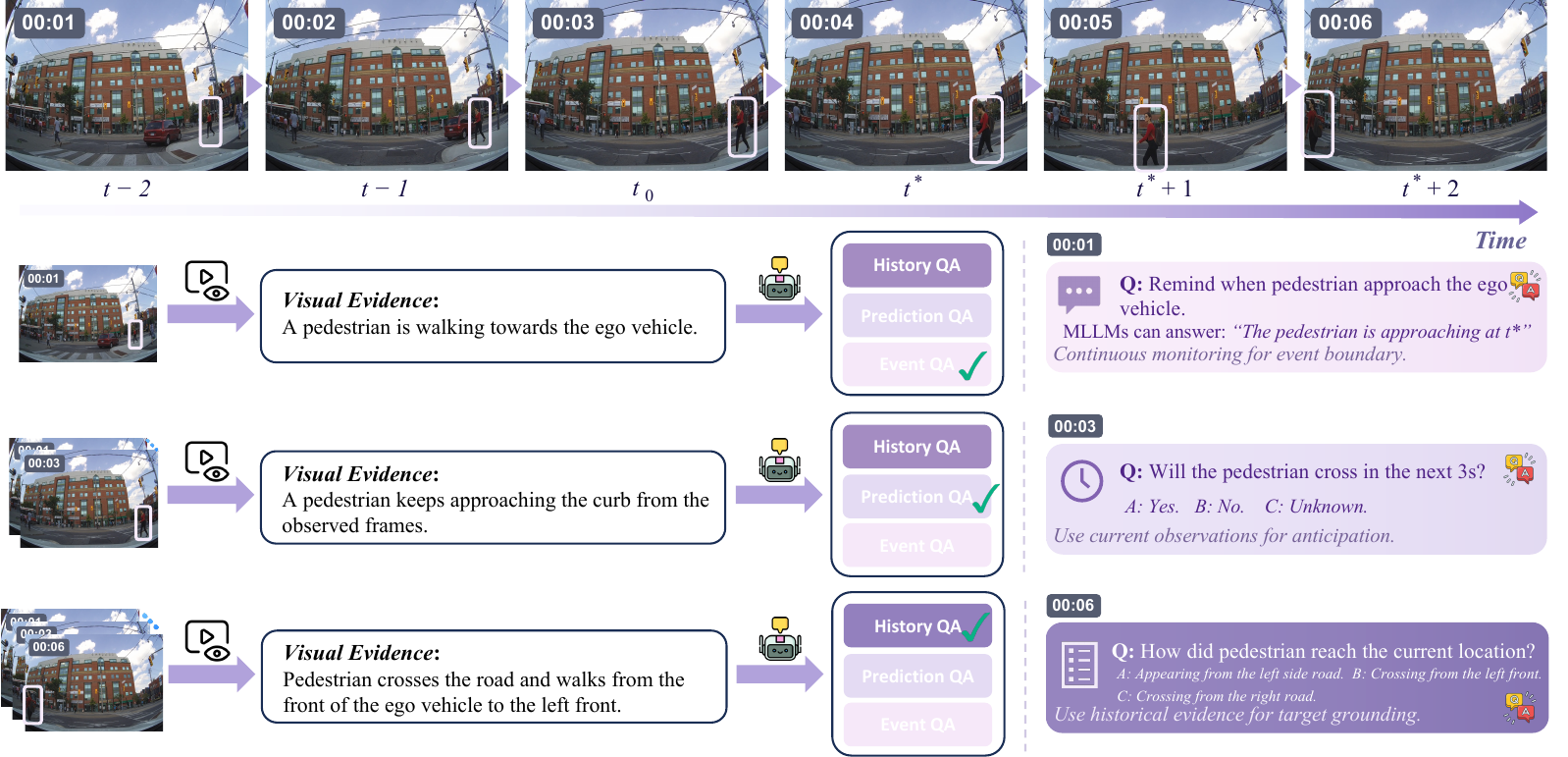}
    \caption{\textbf{Illustration of event-centric task association in StreamDriveBench}. Three complementary QA types are linked to the same pedestrian-crossing event, each with distinct temporal evidence and response requirements.}\label{fig:event_task_association}
    \vspace{-2mm}
\end{figure*}

Figure~\ref{fig:event_task_association} illustrates how a single event record can support the three task types in StreamDriveBench. The example follows a pedestrian-crossing event over a shared timeline. All questions refer to the same target and event progression, but differ in their observation cutoff and response requirement. Event QA is injected before the target condition is satisfied and requires the model to continuously monitor the stream, remain silent beforehand, and answer when the condition first becomes observable. Prediction QA is asked at an earlier time and tests whether the model can anticipate the near-future outcome from the currently available evidence. History QA is asked after the event becomes clear and requires the model to use past observations to explain the target’s current state or location. By associating these questions with the same event record, StreamDriveBench enables direct analysis of whether historical grounding, future anticipation, and timely event confirmation are coordinated on the same evolving driving event.
\begin{table*}[t]
  \centering
  \caption{\textbf{Source-wise statistics of StreamDriveBench}. Video Scale denotes the number of selected videos or video intervals, and Selected Duration indicates their cumulative duration in hours. History, Prediction, and Event QA report task-specific question counts, while Total QA and Event Number denote the total number of questions and QA-associated event groups, respectively. Durations are rounded to two decimal places.}
  \label{tab:source_statistics}
  \setlength{\tabcolsep}{4.6pt}
  \setlength{\aboverulesep}{0pt}
  \setlength{\belowrulesep}{0pt}
  \renewcommand{\arraystretch}{1.1}
  \small
  \begin{tabular}{r|ccccccc}
    \toprule
    \textbf{Data Source} & \textbf{Video Scale} & \textbf{Duration (h)} & \textbf{History QA}
      & \textbf{Prediction QA} & \textbf{Event QA} & \textbf{Total QA} & \textbf{Event Number}  \\
    \midrule
    nuScenes~\cite{caesar2020nuscenes}
      & 50 & 0.27 & 25
      & 10 & 15 & 50 & 28  \\
    PIE~\cite{rasouli2019pie}
      & 53 & 8.42 & 127
      & 102 & 157 & 386 & 151  \\
    KITTI-360~\cite{liao2022kitti360}
      & 18 & 2.19 & 98
      & 81 & 92 & 271 & 114  \\
    BDD100K~\cite{yu2020bdd100k}
      & 50 & 0.56 & 40
      & 19 & 43 & 102 & 55  \\
    Boreas~\cite{burnett2023boreas}
      & 125 & 11.95 & 108
      & 68 & 106 & 282 & 129  \\
    OpenDV-YouTube~\cite{yang2024genad}
      & 352 & 76.62 & 302
      & 272 & 270 & 844 & 338  \\ \midrule
    \textbf{Total}
      & 648 & 100.00 & 700
      & 552 & 683 & 1935 & 815  \\
    \bottomrule
  \end{tabular}
  \vspace{-2mm}
\end{table*}

\subsection{Event Discovery and QA Generation}
\label{sec:supp_event_generation}

\paragraph{Temporal preprocessing and event discovery.}
We construct questions around verified driving events rather than generating questions directly from arbitrary frames. In the documented implementation, videos are decoded onto a 1-FPS timestamp grid and letterboxed to $910\times512$ pixels without changing aspect ratio. Missing, non-monotonic, or stale observations are treated as unavailable evidence rather than interpolated. The source-specific discovery procedure partitions each video into non-overlapping windows of at most 30 seconds and retains at most one confirmed event per window. A generation model \texttt{gpt-6-astra} first examines the window and proposes salient atomic state transitions, such as starting, turning, crossing, or signal changes. Each proposal specifies the target, behavior, states before and after the change, approximate time, supporting observations, and uncertainty. Discovery does not produce questions or reference answers, and a window may yield no event if the visual evidence is insufficient.

\paragraph{Independent boundary confirmation.}
A separate verification call re-examines each proposal using densely sampled observations from the discovery window. It must identify the last sampled second at which the specified change is absent and the immediately following \emph{first observable} second at which the change is supported. The two adjacent observations must be visually clear and refer to the same target. Proposals with ambiguous identity, occlusion, or unsupported transitions are rejected. The confirmed event record retains the actor, behavior, transition states, evidence timestamps, window bounds, and a stable event identifier. This boundary refers to the first observable sample on the 1-FPS grid, not the exact physical onset between frames.

\paragraph{Event-linked question authoring.}
For each confirmed event, a shared authoring request attempts one question for each requested task family: History QA, Prediction QA, and Event QA, while preserving the common event identifier. A family is omitted with an explicit evidence-based reason if no valid question can be formulated; complete triplets are not forced. The author receives the completed discovery window and verified event, which supports offline construction of questions and plausible distractors but does not constitute causal inference. Each question specifies a query time, a task-appropriate history start, mutually exclusive answer choices, and evidence references. Wording is constrained to natural, concise driving-related questions that do not reveal future outcomes, frame indices, or internal annotations. The author does not supply the final reference label; separate checks establish that label and its temporal support.

\paragraph{Task-specific temporal requirements.}
\textbf{History QA} asks about a currently identifiable target or state whose answer requires earlier visual observations; a question answerable from the current frame alone is not retained. \textbf{Prediction QA} asks which observable action or change occurs in a causal future interval. The documented protocol uses the three-second interval $(t,t+3]$, rather than an exact state lookup at $t+3$; when multiple candidate actions can occur, the question must unambiguously ask for the first one or be omitted. \textbf{Event QA} introduces a conditional request while one atomic, observable condition is still unmet. The model must remain \texttt{SILENT} until its first observable satisfaction and then select a non-\texttt{SILENT} answer. An event-specific monitoring interval is fixed before independent checking, and cannot be shortened afterward to manufacture a negative example. History and Prediction QA contain 2-4 answer choices; Event QA adds exactly one \texttt{SILENT} choice to its 2-4 content choices.

\paragraph{Preflight checks and annotation separation.}
Deterministic preflight checks validate temporal placement, causal history bounds, prediction horizons, monitoring durations, choice counts, and the absence of answer-revealing text or invalid response options before model-based verification. Accepted questions retain their links to the confirmed event, but incomplete event groups are permitted. Released model inputs are separated from evaluator-only information: questions, choices, and input policies are stored independently of reference answers, evidence timestamps, trigger times, and event-link annotations. The implementation also records option-position balancing, with \texttt{SILENT} kept in the final position, as well as input hashes and processing checkpoints to support auditing.

\subsection{Automatic QA Verification}
\label{sec:supp_qa_verification}

\paragraph{Independent and causal checks.}
Verification is conducted through separate model calls and structured validation rules, rather than accepting the generation model's proposed questions at face value. In particular, label-determination checks are not given an author-provided correct answer. A candidate is retained only when its target, answer options, supporting observations, and temporal requirements pass the applicable checks. Failed candidates are rejected with recorded reasons; automatic acceptance is tracked separately from subsequent human approval.

\paragraph{History QA: historical necessity.}
Two complementary evaluations test whether the reference answer genuinely depends on history. A current-frame-only check rejects questions that can already be answered unambiguously at the query time. A full-history check must independently identify the target, verify a unique supported answer, and identify at least one relevant observation preceding the current frame. Questions with ambiguous choices, insufficient earlier evidence, or future-dependent wording are discarded.

\paragraph{Prediction QA: causal validity and recorded outcome.}
Prediction QA uses two separate evidence cutoffs. A prefix-only check inspects observations no later than the query time to confirm target identifiability, natural wording, plausible alternatives, and absence of future-outcome leakage. A separate label check examines the recorded future interval $(t,t+3]$ and selects the answer supported by an observable action or change, including transient actions within that interval. Candidates are rejected when evidence is missing, more than one alternative is satisfied without an explicit first-action rule, or the question reduces to an unsupported endpoint-state lookup. The future interval is used only for offline labeling, never as query-time model input.

\paragraph{Event QA: injection validity and trigger localization.}
An injection-time check first confirms that the target is identifiable and the stated condition is a single observable driving-state transition that has not yet occurred. A separate monitor then inspects each scheduled one-second observation without receiving the proposed trigger time, answer, or positive/negative label. For a positive case, it must locate the \emph{first} clear satisfaction of the condition and the preceding absent observation. A further boundary audit verifies that the evidence still calls for \texttt{SILENT} immediately before the trigger and supports the specified non-\texttt{SILENT} content answer at the trigger. For a negative case, the condition must remain absent throughout the complete preselected monitoring interval, with sufficient target visibility; disappearance, occlusion, or an unsuitable cutoff cannot be treated as proof of non-occurrence. Questions are rejected if the condition is already satisfied at injection, is compound or ambiguous, or is supported only at a later-than-first trigger.

\paragraph{Event association and final checks.}
A final independent check compares each question with its event record to verify target consistency, the same behavior episode and atomic transition, option coverage, and absence of semantic duplicates. Questions sharing only a target or broad context are distinguished from those linked to the same annotated transition; strict three-task groups require a common transition. Invalid associations or missing correct choices are rejected, while otherwise valid questions need not be discarded solely because another task family is unavailable. Verification outputs preserve evidence references and rejection reasons for inspection. These model-assisted audits reduce unsupported or temporally invalid annotations but cannot eliminate all outcome-aware authoring bias, and do not replace human review. In particular, an automatically verified item should not be described as human-approved unless its separate review status confirms this.

\paragraph{Prompt templates.}
The following templates in Table~\ref{tab:app_discovery_prompt} and Table~\ref{tab:app_task_prompts} reproduce the documented instructions for the
general event-discovery and QA-generation stages.
The shared authoring contract applies to all three QA types, followed by the
corresponding task-specific directive. Runtime images, event records, and
structured output schemas are provided separately.

\subsection{Human Verification}
\label{sec:supp_human_verification}

Following automatic verification, candidate QA pairs undergo
manual inspection against their original timestamped driving
videos. Reviewers first examine the visual observations
available at the corresponding query time before consulting
reference answers. They check target identity, question clarity,
answer uniqueness, option validity, temporal consistency, and
the sufficiency of supporting visual evidence.

Task-specific criteria are further applied. For \textbf{History
QA}, reviewers verify that the answer genuinely requires
historical observations rather than the current frame alone.
For \textbf{Prediction QA}, they ensure that the question does
not reveal future information and that the reference answer
matches the recorded outcome within the specified horizon.
For \textbf{Event QA}, reviewers sequentially inspect the
monitoring interval to confirm that the condition is unmet at
injection and identify its first observable boundary. Positive
cases must support silence before the boundary and a correct
answer at the boundary, while negative cases require sufficient
visibility to establish that the condition never occurs during
monitoring.

Reviewers also verify that associated questions refer to the
same target and event transition. Ambiguous wording, incorrect
options, unsupported answers, or inaccurate temporal
annotations are revised when possible, while cases lacking
sufficient visual evidence are rejected. Revised questions are
rechecked against the video before approval. This process
complements automatic verification by reducing annotation
ambiguity and ensuring that reference answers and temporal
boundaries are grounded in observable visual evidence.

\section{Evaluation Protocol and Implementation Details}
\label{sec:supp_eval}

\subsection{Causal Input Construction}
\label{sec:supp_eval_causal}
\paragraph{Question and observation boundaries.}
Every public question has a unique identifier, episode and source identifiers, a family label, \texttt{query\_second}, and a \texttt{model\_input} object containing the question and canonical answer choices. Task-specific fields may include a target description, event predicate, monitoring instruction, prediction horizon, and prediction semantics. The \texttt{input\_policy} specifies the causal prefix cutoff, selected history start, monitoring deadline, and independent-session policy. History and Prediction QA are single-shot tasks; Event QA is repeatedly evaluated from injection to its prescribed deadline and includes exactly one \texttt{SILENT} choice. Questions have two to five candidate choices in total, identified by uppercase letters.

For a decision at integer second $t$, the allowed sampled times are
\begin{equation}
  \mathcal{T}(t)=\{\max(h,t-15),\ldots,t\},\qquad
  h=\lceil t_{\mathrm{selection\ start}}\rceil,
  \label{eq:supp_causal_window}
\end{equation}
\begin{lstlisting}[caption={Shared autonomous instruction used for visual-model evaluation.},label={lst:supp_autonomous_header},basicstyle=\ttfamily\footnotesize,breaklines=true,breakatwhitespace=true,frame=single,columns=fullflexible,keepspaces=true]
You are a driving video assistant viewing chronological forward camera images at 1 FPS. Use only observations supplied through the current time. For Prediction QA, predict the requested future state without future images. For History QA, use visible history to interpret the current state. For Event QA, respond with the option meaning SILENT until the requested NEW event becomes visibly established after injection; then answer immediately. Turn excludes ordinary lane changes and road-following curvature unless explicitly stated otherwise. Return ONLY one uppercase supplied option letter, without text, punctuation or explanation.
\end{lstlisting}

\begin{lstlisting}[caption={Variable-field prompt template following the shared autonomous instruction. Task-specific fields are inserted only when applicable.},label={lst:supp_prompt_fields},basicstyle=\ttfamily\footnotesize,breaklines=true,breakatwhitespace=true,frame=single,columns=fullflexible,keepspaces=true]
Task: {family}. Injection/query time: {query_second} seconds. Current time: {t} seconds.
Only absolute times [{first_supplied_second}, {t}] seconds are supplied. Native video time zero corresponds to absolute {first_supplied_second} seconds. No earlier memory or previous answers are supplied.
Target at injection: {target_description}
{question}
{monitoring_instruction_if_present}
Prediction semantics: {prediction_semantics_if_AD}
Review ALL supplied historical frames before predicting at the unchanged query time. Available history spans {t-first_supplied_second} seconds; the requested maximum is 15 seconds. No future frames are supplied.
Your first non-SILENT response is final and cannot be corrected. Select your response NOW.
A. {choice_A}
B. {choice_B}
...
\end{lstlisting}
where samples are taken at one-second steps. Thus, a full 15-second causal window contains at most 16 frames, including the current frame; no later frame is supplied. When the selected clip starts within the window, the sequence is truncated without padding, time shifting, or interpolated history. A prepared frame is accepted only if its source timestamp differs by at most 0.5 seconds from the requested integer second and its observation is valid. Every Event QA poll constructs its own causal window ending at that poll time, rather than inheriting previous frames or answers.

\subsection{Prompt Construction}
\label{sec:supp_eval_prompt}
\paragraph{Shared instruction and task-specific fields.}
All visual models receive the same autonomous system instruction shown in Listing~\ref{lst:supp_autonomous_header}. It requires chronological visual reasoning, prohibits future-frame use, distinguishes prediction from observation, and requires exactly one offered uppercase choice letter. The prompt then identifies the task family, injection/query time, current time, supplied timestamp range, target description, question, applicable monitoring instruction or prediction semantics, and answer options in their original order. History QA asks for the current state using supplied history; Prediction QA answers once at its original query time for the annotated future interval. For Event QA, the model is explicitly instructed that its first non-\texttt{SILENT} response is final and cannot be corrected. The complete variable-field prompt format is reproduced in Listing~\ref{lst:supp_prompt_fields}.

\begin{lstlisting}[caption={Given-trigger-time oracle system instruction.},label={lst:supp_oracle_header},basicstyle=\ttfamily\footnotesize,breaklines=true,breakatwhitespace=true,frame=single,columns=fullflexible,keepspaces=true]
You are a driving video assistant viewing chronological forward camera images at 1 FPS. This is a given-trigger-time diagnostic: the monitoring condition is confirmed to occur at the current supplied time. Use only observations through this time and select the non-SILENT option describing the observed outcome. You do not need to decide when to respond. Return ONLY one uppercase supplied option letter, without text, punctuation or explanation.
\end{lstlisting}
\paragraph{Given-trigger diagnostic.}
Oracle-trigger answering uses a separate instruction specifying that the monitored condition is confirmed to occur at the currently supplied time. The model sees the same causal visual information, original question, target, and answer options, but is asked to select the observed non-\texttt{SILENT} answer immediately; it does not decide when to respond. The diagnostic prompt additionally states: ``ORACLE-TIME DIAGNOSTIC ONLY: The condition is confirmed at the current supplied time. Answer the observed outcome NOW; do not wait for a later frame.'' The oracle is evaluated only on the 572 positive Event QA questions, with the causal cutoff set to the privately annotated trigger. It therefore provides both timing and an event-occurrence cue, not timing alone. The complete prompt format is reproduced in Listing~\ref{lst:supp_oracle_header}.

\providecommand{\sdbPromptCode}[1]{{\ttfamily\scriptsize\raggedright\detokenize{#1}\par}}
\begin{table*}[t]
\centering
\setlength{\tabcolsep}{7pt}
\renewcommand{\arraystretch}{1.13}
\footnotesize
\caption{Event discovery and shared QA-authoring prompt templates. Event proposals are verified before question authoring; authoring receives only confirmed event records. }
\label{tab:app_discovery_prompt}
\begin{tabular}{@{}>{\raggedright\arraybackslash}p{.19\textwidth}|>{\raggedright\arraybackslash}p{.74\textwidth}@{}}
\toprule
\textbf{Stage} & \textbf{Documented prompt text} \\
\midrule
{\bfseries Event discovery} &
  {\sdbPromptCode{Discover driving events ONLY; do not generate questions or answers. Images cover exactly one ownership window [start,end_exclusive), without neighboring context. Select at most max_events distinct salient events with a visible atomic transition and before/after evidence INSIDE the window. Prefer interactions, stop/start, crossing, turning and signal changes. Use absolute integer seconds. No hidden intent, metric speed or inferred telemetry. Do not duplicate the same actor's same atomic transition or relabel an ongoing state. Rank by clarity and return no events if unsupported. Candidates require independent boundary confirmation.}}
\\
\midrule
{\bfseries Shared QA authoring} &
  {\sdbPromptCode{Generate driving QA ONLY for the supplied confirmed_events. Their boundaries have already passed independent verification. Do not invent events, change their identifiers or boundaries, or attach questions to a rejected event. All events share the supplied window images: return exactly one question_set per confirmed event_id.}}\par\vspace{2pt}
  {\sdbPromptCode{For EACH event actively attempt one question for EACH requested_families entry concerning the same identifiable actor and continuous behavior episode. Never silently omit a family: provide either exactly one question or an explicit evidence-based omission reason for each requested family. Never generate a family absent from requested_families. Do not invent unsupported questions to fill quotas. Do not output answers. Avoid duplicate model inputs across events.}}\par\vspace{2pt}
  {\sdbPromptCode{Every question specifies history_start_second. Select only the history needed for the question, from ownership_start through query_second, with query_second-history_start_second <= 30. A full past 30 seconds is not required. HGI needs an earlier observation; AD and ETP may use zero history when sufficient. Questions must use a currently identifiable target, avoid future attributes and event labels, and cite only observations available at query_second in rationale_from_prefix.}}\par\vspace{2pt}
  {\sdbPromptCode{The author sees the complete discovery window and the confirmed event. This is offline, outcome-aware authorship, not a causal prediction. Subsequent independent audits must establish causal validity and answer support.}}
\\
\bottomrule
\end{tabular}
\end{table*}

\begin{table*}[t]
\centering
\setlength{\tabcolsep}{7pt}
\renewcommand{\arraystretch}{1.13}
\footnotesize
\caption{Task-specific QA generation prompts. Each directive is combined with the shared contract in Table~\ref{tab:app_discovery_prompt}; it is not an independent prompt detached from the confirmed event record.}
\label{tab:app_task_prompts}
\begin{tabular}{@{}>{\raggedright\arraybackslash}p{.19\textwidth}|>{\raggedright\arraybackslash}p{.74\textwidth}@{}}
\toprule
\textbf{Stage} & \textbf{Prompt text} \\
\midrule
{\bfseries History QA } &
  {\sdbPromptCode{HGI: Ask about a CURRENT state or identity that genuinely needs historical visual evidence, not a fact available from the latest frame and not an arbitrary time lookup. Use the shortest useful history within the discovery window (at most 30 seconds before query_second). Include at least one earlier observation. Give 2--4 plausible, mutually exclusive choices and do not presuppose the answer or a future event. Use a concise current target description. Do not expose timestamps or benchmark terminology in the question.}}
\\
\midrule
{\bfseries Prediction QA } &
  {\sdbPromptCode{AD: Ask what the designated target will visibly do in the next few seconds, with horizon_seconds=3 and evaluation interval (query_second, query_second+3]. The query must precede the confirmed transition and the full interval must lie inside the discovery window. Give 2--4 plausible alternative actions or changes, with no SILENT option and no assertion of the actual future outcome. If multiple alternatives occur in the interval, ask for the FIRST action/change or omit the question. Do not turn the task into an exact future-frame state lookup.}}
\\
\midrule
{\bfseries Event QA} &
  {\sdbPromptCode{ETP: Ask the model to stay silent until ONE observable, atomic driving-state condition becomes true for the currently identifiable target, then answer a concrete discriminative question. The condition must be false at injection and plausibly may or may not occur. Use 2--4 non-SILENT choices plus exactly one SILENT choice. Non-SILENT choices describe possible answers when the condition triggers; they must not encode timeout, non-occurrence, lost visibility, or a hard-coded output token. Do not use compound and/or predicates, camera exit, vague ``soon'', or hidden physical attributes. Prefer a visible stop, start, turn, lane change, crossing, or signal transition.}}\par\vspace{2pt}
  {\sdbPromptCode{Choose monitor_duration_seconds once before independent monitoring. It must be an event-specific complete interval of 1--60 seconds that contains the confirmed transition and any necessary post-transition context. Explain the choice in monitor_duration_reason. Do not shorten the interval after verification to manufacture a negative example, and omit the question when no meaningful complete interval exists.}}
\\
\bottomrule
\end{tabular}
\end{table*}

\subsection{Execution Protocol}
\label{sec:supp_eval_execution}
Each question is evaluated independently. Before each call, the adapter starts a fresh episode, observes the selected frames chronologically, issues the prompt, and ends the episode to clear model state. No hidden state, visual frame, or answer is carried across questions or Event QA polling steps. History and Prediction QA each produce one model response at the query time. Event QA is polled every integer second from injection to its question-specific deadline; monitoring terminates on the first non-\texttt{SILENT} answer, an invalid response, or completion of the monitoring interval. A later correction cannot undo an earlier commitment. When batching is supported, only independent questions are combined; future polling steps are never supplied in advance. Each polling step is checkpointed, and resumed runs validate saved timestamps and visible frame lists against the same causal protocol.

\subsection{Visual Representation and Transport}
\label{sec:supp_eval_visual}
The common visual input is a prepared RGB \texttt{CAM\_FRONT} image with its source aspect ratio preserved. A 36-pixel black header showing \texttt{FRONT | source time <absolute> seconds} is added to each frame; these absolute timestamps are visible to the model. API requests send the chronological frames as lossless PNG images preceded by text identifying each frame time. The documented GPT-5.6 Sol adapter requests high-detail images and disables server-side storage (\texttt{store=false}). Local processors may apply model-specific resizing or normalization after receiving the same ordered frames and timestamps. Video-time response offsets are consequently distinct from wall-clock inference latency, which the stated scoring metrics do not measure.

\subsection{Models and Inference Settings}
\label{sec:supp_eval_models}
 The eight local video MLLMs use greedy decoding (\texttt{do\_sample=false}), a 16-token response budget, batch size two, and \texttt{bfloat16} and FlashAttention 2 where supported. Streaming-model adapters use one independent stream per question, batch size one, chronological contiguous frames, a 16-token response budget, and greedy decoding; the stream state is reset between questions and polling calls. 
 The four proprietary MLLMs are evaluated through their respective APIs. All models follow the same causal evaluation protocol, receiving chronologically ordered visual observations
 and standardized task instructions. Each request is independent, without retaining
 conversation history or model state across questions or Event QA polling steps.
 Provider-specific inference parameters are configured separately, with deterministic decoding used where supported. All responses undergo the same option-letter parsing and scoring procedures.

\begin{table*}[t]
\centering
\caption{\textbf{Evaluation metrics and fixed denominators}. No-response, invalid, and mistimed outcomes are retained as failures under the corresponding criterion.}
\label{tab:supp_metric_denominators}
\small
\setlength{\tabcolsep}{6pt}
\renewcommand{\arraystretch}{1.12}
\begin{tabular}{@{}p{0.30\textwidth}p{0.48\textwidth}r@{}}
\toprule
Metric & Success criterion & Population \\
\midrule
History / Prediction Accuracy & Correct choice at the corresponding query time & 700 / 552 questions \\
Event Accuracy & Correct\&Timely for positive; continuous valid silence for negative & 683 questions \\
Overall / Average Accuracy & Pooled correctness / unweighted mean of three task accuracies & 1,935 / three tasks \\
$J_{HP}$, $J_{HE}$, $J_{PE}$, $J_{HPE}$ & All indicated QA types succeed within each group & Same 444 groups \\
Correct\&Timely & Positive Event QA: correct terminal choice, $t_r\in[t_g,t_g+1]$ & 572 positive \\
Answer Accuracy & Positive Event QA: correct terminal choice regardless of timing & 572 positive \\
On-time Rate & Positive Event QA: valid terminal choice in the timing window & 572 positive \\
Correct Silence & Negative Event QA: valid \texttt{SILENT} at every poll & 111 negative \\
Oracle Answer Accuracy & Correct choice at the supplied trigger with occurrence cue & 572 positive \\
\bottomrule
\end{tabular}
\end{table*}

\subsection{Output Parsing and Invalid Responses}
\label{sec:supp_eval_parsing}
A valid response is an offered uppercase choice letter (\texttt{A}--\texttt{E}). The parser also accepts a letter followed by ``\texttt{.}'' or ``\texttt{)}'' and the exact offered option text (ignoring a final period). Other prose, lowercase or multiple letters, mismatched explanation text, and the literal word \texttt{SILENT} without its option letter are invalid. Invalid History or Prediction answers count as incorrect; an invalid Event QA output is terminal and receives no credit. Prior to a terminal response, each Event QA poll must parse to the offered \texttt{SILENT} option. Missing, duplicated, noncausal, or post-termination polling steps invalidate the trace. No-response and invalid cases remain in fixed evaluation denominators; scores are not conditioned on a model having responded.

\subsection{Metrics and Scoring}
\label{sec:supp_eval_metrics}
\paragraph{Individual-task metrics.}
History, Prediction, and Event accuracies use fixed denominators of 700, 552, and 683 questions, respectively. Event QA counts a positive case as successful only when the first terminal answer is correct and timely, and a negative case only when all monitoring responses are valid \texttt{SILENT}. \emph{Overall Accuracy} pools successful questions over all 1,935 items; \emph{Average Accuracy} is the unweighted mean of the three task accuracies, computed before display rounding.
\begin{figure*}[!t]
	\centering
		\includegraphics[width=\textwidth]{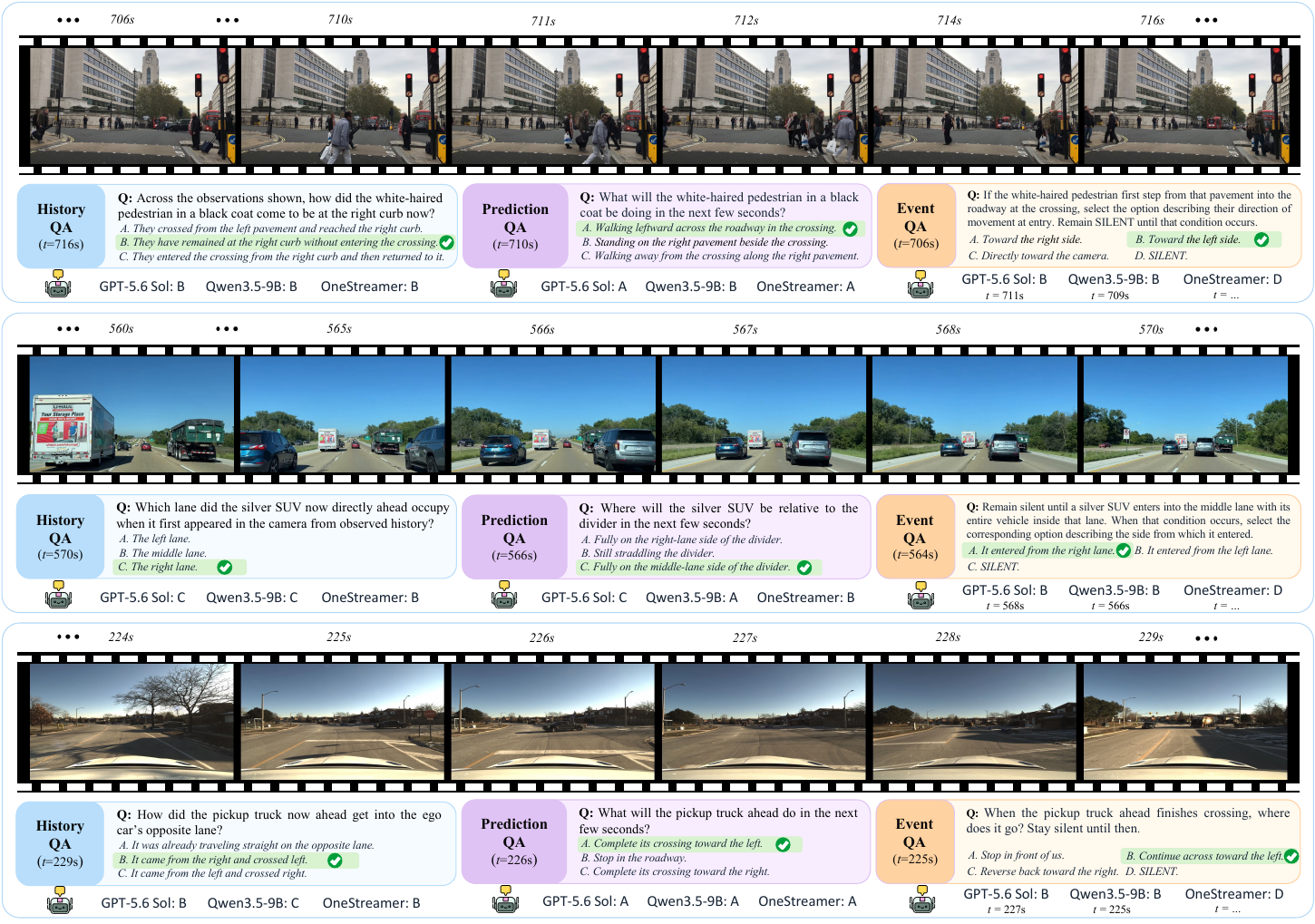}
    \caption{\textbf{Additional qualitative examples of StreamDriveBench}. Three driving events illustrate event-linked History, Prediction, and Event QA. Green checkmarks indicate ground-truth answers, while model predictions and response timestamps reveal differences in answer correctness and event-triggering behavior.}\label{fig:additional_qualitative_examples}
    \vspace{-2mm}
\end{figure*}

\paragraph{Joint-task metrics.}
Let $G$ denote the 444 complete event groups, each containing one
question from each of the three QA families. For each group $g\in G$,
let $H_g,P_g,E_g\in\{0,1\}$ indicate whether its History, Prediction,
and Event QA questions are successful, respectively. Event QA counts
as successful only if the first non-\texttt{SILENT} response is correct
and timely for a positive case, or valid \texttt{SILENT} is maintained
throughout monitoring for a negative case. We define:
\begin{equation}
    J_{HP}  = \frac{1}{|G|}\sum_{g\in G} H_g P_g,
\end{equation}
\begin{equation}
    J_{HE}  = \frac{1}{|G|}\sum_{g\in G} H_g E_g,
\end{equation}
\begin{equation}
    J_{PE}  = \frac{1}{|G|}\sum_{g\in G} P_g E_g,
\end{equation}
\begin{equation}
    J_{HPE} = \frac{1}{|G|}\sum_{g\in G} H_g P_g E_g.
\end{equation}

Each product is one only when all indicated tasks succeed. A pairwise
metric does not depend on the third task: for example, a group with
$H_g=P_g=1$ and $E_g=0$ contributes to $J_{HP}$ but not to $J_{HE}$,
$J_{PE}$, or $J_{HPE}$. All four metrics use the fixed denominator
$|G|=444$, including groups with incorrect, invalid, or mistimed
responses, and the resulting fractions are multiplied by 100 when
reported as percentages. They are not products or averages of
individual-task accuracies.

\paragraph{Event QA diagnostics.}
For a positive example with annotated first-observable trigger $t_g$ and first terminal response at $t_r$, a valid response is on time exactly when $0\leq t_r-t_g\leq1$ second. \emph{Correct\&Timely} requires both a correct option and this timing condition. \emph{Answer Accuracy} scores correct terminal options regardless of when they occur, while \emph{On-time Rate} scores valid responses within the window regardless of content. Each uses all 572 positive questions. \emph{Correct Silence} uses all 111 negative questions and requires valid \texttt{SILENT} at every poll through the deadline. \emph{Oracle Answer Accuracy} evaluates one answer at the annotated trigger, with the occurrence cue, on the same 572 positives. Table~\ref{tab:supp_metric_denominators} summarizes the metric populations. Since the oracle supplies both a trigger timestamp and an occurrence statement, it is a diagnostic of recognition under a different prompt, not a pure localization measure or a guaranteed upper bound on proactive accuracy.

\section{Human Expert Evaluation}
\label{sec:supp_human_expert}

To contextualize model performance, we additionally evaluate
StreamDriveBench with three human experts. All three experts
have prior experience in benchmark design and autonomous
driving research. They answer the benchmark independently
without access to the reference answers during evaluation.

The human evaluation follows the same protocol as the MLLM
evaluation to ensure a fair comparison. Experts receive the
same task instructions, the same multiple-choice options, and
equivalent visual context under the same temporal constraints.
For History QA and Prediction QA, each expert provides one
answer at the designated query time based only on the visual
observations available up to that time.
Event QA is also conducted under the same protocol. Each
question is injected before the target condition is satisfied,
and the expert monitors the stream under the same causal
visual context and timing requirements as the models. Experts
are required to remain silent before the condition becomes
observable and respond when it first becomes observable.
The first non-silent response is used for scoring. Positive
cases are judged with the same correctness and timeliness
criterion as model evaluation, while negative cases require
maintaining valid silence throughout the monitoring interval.

All questions are evaluated independently, and no reference
feedback is provided during the process. This setup ensures
that human results are directly comparable with model results
under matched visual evidence and response constraints.

\section{Additional Qualitative Examples}
\label{sdbtoc:sec-9}
Figure~\ref{fig:additional_qualitative_examples} presents three event-centric examples involving pedestrian crossing, vehicle lane changes, and road crossing. Each example links History, Prediction, and Event QA to the same driving event, with model responses and their timestamps. The results reveal distinct behaviors across tasks: models may correctly understand or predict an event but confirm it prematurely, while others remain silent after the event becomes observable. These examples further highlight the importance of evaluating response timing alongside answer correctness.

\section{Limitations}
\label{sdbtoc:sec-10}
StreamDriveBench has several limitations. First, it evaluates event-centric understanding on recorded driving videos with multiple-choice questions, so its results should not be interpreted as a direct measure of closed-loop driving safety or end-to-end driving performance. Second, Event QA assesses proactive responding under an explicit monitoring request, rather than fully request-free autonomous hazard discovery. Third, the current evaluation protocol uses a fixed 15-second causal window with state reset between questions, which improves comparability across models but does not capture unlimited long-term memory in continuous deployment. In addition, although the benchmark aggregates data from multiple public sources, its scenarios, geographic coverage, and traffic conventions remain limited, and rule-related questions may still depend on region-specific driving practices. Finally, despite automatic verification and human review, some cases may retain residual ambiguity in temporal boundaries or visual evidence, especially for subtle transitions, partial occlusions, or long-range targets.